\documentclass[10pt,twocolumn,letterpaper]{article}
\ifdefined\pdfminorversion
\fi

\usepackage[pagenumbers]{cvpr}
\usepackage{multirow}
\usepackage{stfloats}
\usepackage{microtype}
\definecolor{cvprblue}{rgb}{0.21,0.49,0.74}
\usepackage[breaklinks,colorlinks,allcolors=cvprblue]{hyperref}
\hypersetup{
  pdftitle={Connecting the Points: Trajectory-Constrained Inference for Event-Based Tiny Object Detection},
  pdfauthor={Wuzhou Quan, Fulong Cai, Liqun Cao, Wen Guo, Mingqiang Wei}
}

\title{Connecting the Points: Trajectory-Constrained Inference\\
  for Event-Based Tiny Object Detection}
\author{%
  Wuzhou Quan$^{1}$\quad Fulong Cai$^{2}$\quad Liqun Cao$^{1}$\quad
  Wen Guo$^{2}$\quad Mingqiang Wei$^{1}$\\[4pt]
  \normalsize $^{1}$Nanjing University of Aeronautics and Astronautics, China\\
  \normalsize $^{2}$Shandong Technology and Business University, China%
}

\begin{document}
\maketitle
\begin{abstract}
Event-based tiny object detection is challenged by sparse, intermittent target responses amid overwhelming background activity.
Existing methods incorporate motion and structural relationships into learned representations or training objectives, but final recognition typically relies on predicted classification scores.
Weak target events may consequently remain undetected despite their compatibility with coherent target trajectories.
We present TraCE (Trajectory-Centric Evidence Modeling), which addresses this ambiguity by making trajectory geometry an explicit part of event assignment.
Its key principle is to separate the events that define a trajectory from those that may be assigned to it.
Motion-Constrained History Retrieval (MCHR) uses motion-guided backtracing to retrieve historical features and aggregates them chronologically to enhance current event representations.
A history-enhanced head proposes recovery candidates, while only events on which it confidently agrees with a reference head serve as trajectory anchors.
Trajectory-Constrained Decoding (TCD) links these anchors into local trajectories, assigns geometrically consistent candidates to them, and suppresses spurious fragments through spatiotemporal filtering.
Candidates can thus enter the final detection without shaping the trajectories that admit them.
On EV-UAV, TraCE achieves 89.61\% IoU, exceeding the best competing method by 10.59 percentage points.
When trained on EV-UAV's original test set (24 sequences) and evaluated on its original training set (99 sequences), TraCE
achieves 77.86\% IoU, outperforming the next-best method by 21.87 percentage points.
These results suggest that event-based tiny object detection benefits from our trajectory-centric formulation.
Code will be released.
\end{abstract}

\section{Introduction}
\label{sec:intro}

\begin{figure*}
    \centering
    \includegraphics[width=1\linewidth]{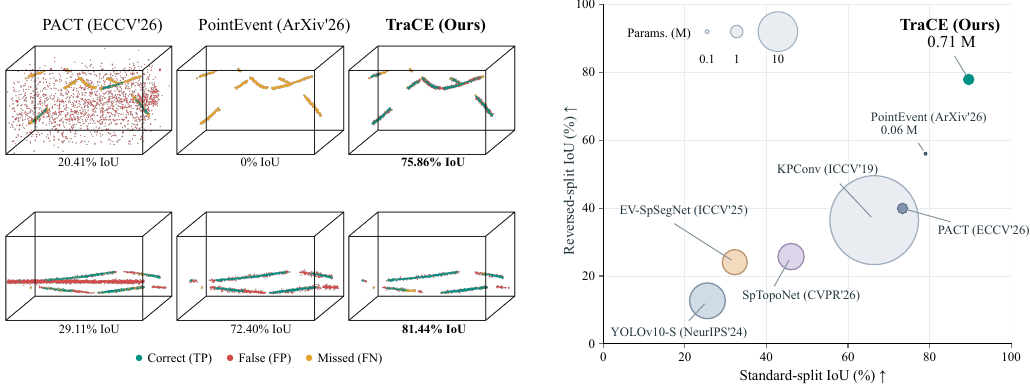}
    \caption{
    Qualitative and quantitative comparisons on EV-UAV.
    \textbf{Left:} Event-level predictions of PACT, PointEvent, and TraCE.
    \textbf{Right:} IoU under the standard and reversed splits. Bubble size indicates parameter count.
    SpTopoNet results use our reimplementation.
}
    \label{fig:teaser}
\end{figure*}

Detecting tiny objects in complex environments is a challenging problem in event-based vision, particularly for UAV surveillance applications.
Unlike conventional frame-based cameras, event cameras asynchronously record pixel-wise brightness changes with microsecond-level temporal resolution and high dynamic range~\cite{Gallego2022Survey}.
However, tiny targets occupy only a few pixels and provide limited appearance information, making their detection heavily dependent on motion cues.
Such targets often generate sparse and fragmented event responses that are easily overwhelmed by background clutter and noise.
The challenge is therefore to identify reliable target evidence from weak and irregular spatiotemporal observations.

Early studies approached event-based motion perception through optical flow estimation, motion segmentation, and motion-model fitting~\cite{Benosman2014Flow,Mitrokhin2020EventSurfaces,Zhou2023GraphCuts,Lu2021Cascaded,Mondal2021GraphClustering}.
Small-object and UAV-oriented studies have explored motion-based processing~\cite{Sun2022SmallObjects}, event-frame detection~\cite{Mandula2024UAV}, event-RGB fusion~\cite{Magrini2024NeRDD}, and point-based recognition~\cite{Magrini2025EVFlying}.
Learning-based detectors have further investigated event representations and recurrent processing~\cite{DeTournemire2020Dataset,Perot2020RED,Li2022ASTM}, sparse graph networks~\cite{Schaefer2022AEGNN}, spiking neural networks~\cite{Cordone2022SNN,Su2023EMSYOLO,Luo2024SpikeYOLO}, Transformers~\cite{Gehrig2023RVT,Peng2023GET,Peng2024SAST}, and physics-inspired feature propagation~\cite{Wang2025Heat}.
These approaches provide different ways to process asynchronous observations, but extracting discriminative evidence remains difficult when a target has extremely limited spatial support.

Recent approaches have therefore placed increasing emphasis on motion modeling.
EV-SpSegNet~\cite{Chen2025EVUAV} exploits spatiotemporal correlations to identify continuous target responses.
SpTopoNet~\cite{He2026SpTopoNet} introduces topological constraints to preserve trajectory integrity.
PACT~\cite{Guo2026PACT} models feature evolution through velocity-guided advection, while PointEvent~\cite{Wu2026PointEvent} accumulates dispersed motion evidence through complementary event serializations.
These methods demonstrate the importance of motion continuity and temporal information aggregation for detecting tiny targets.

Despite these advances, motion-aware representations do not necessarily translate into trajectory-consistent detection decisions.
In these approaches, motion and structural relationships primarily shape the representations or training objectives from which event-level scores are obtained.
Although these scores already incorporate contextual information, final event assignments remain largely determined by classification confidence.
A genuine target event may therefore be rejected because its score falls below the decision threshold, even when it is geometrically compatible with a target trajectory identified from other observations.
Simply lowering the threshold can recover such events, but also introduces additional background responses.
The remaining challenge is therefore how to use motion structure directly in determining the final target event set.

We argue that trajectory geometry should explicitly participate in event assignment.
The key distinction is between the evidence required to establish a target trajectory and the observations that can be assigned to that trajectory.
An observation that is insufficiently reliable to define a trajectory may still be recognized as a target event once the trajectory has been established.
Conversely, allowing uncertain observations to determine the recovery path can cause background responses to influence subsequent event recovery.
Since background activity may also exhibit temporal coherence, trajectory construction must remain anchored in learned target evidence.
This motivates trajectory-constrained inference, in which classification confidence and trajectory geometry jointly determine event membership.

We present TraCE (Trajectory-Centric Evidence Modeling), which integrates Motion-Constrained History Retrieval (MCHR) with Trajectory-Constrained Decoding (TCD).
MCHR uses motion-guided backtracing to locate historical candidates according to estimated velocity.
It retrieves and geometrically weights historical features from previous time windows, aggregates them chronologically, and integrates the resulting representation into the current query.
The resulting history-enhanced features provide temporal information for identifying weak target candidates.

TraCE separates candidate discovery from trajectory-anchor selection through two prediction heads.
A history-enhanced head proposes recovery candidates, while high-confidence agreement with a reference head selects anchors for trajectory construction.
TCD connects these anchors into local trajectories and recovers non-anchor candidates that are geometrically consistent with them.
Spatiotemporal filtering further removes spurious fragments.
Candidate events can thus be included in the final detection without being used as trajectory anchors.
Together, MCHR and TCD incorporate motion relationships into both temporal representation learning and final event assignment.

We evaluate TraCE on EV-UAV under both the standard protocol and a reversed train-test split.
Under the standard protocol, TraCE achieves 89.61\% IoU, exceeding the strongest baseline by 10.59 percentage points.
We additionally train on the original test set of 24 sequences and evaluate on the original training set of 99 sequences.
This reversed protocol examines whether the performance advantage persists when the roles of the two data splits are exchanged.
With all compared methods trained under the same protocol, TraCE achieves 77.86\% IoU, outperforming the next-best method by 21.87 percentage points.
These results demonstrate consistent advantages across both evaluation directions and motivate a trajectory-centric formulation of detection from incomplete event observations.

Our contributions are summarized as follows:
\begin{itemize}
    \item We introduce TraCE, a trajectory-centric detection framework that explicitly incorporates trajectory geometry into final event assignment, extending motion modeling beyond representation learning.

    \item We design MCHR and TCD to integrate motion-guided historical retrieval with trajectory-constrained decoding.
    A dual-head mechanism separates recovery candidates from trajectory anchors, enabling weak-event recovery while controlling which observations define the recovery paths.

    \item We evaluate TraCE under both the standard EV-UAV protocol and a reversed train-test split, demonstrating substantial performance improvements in both directions, including the setting with only 24 training sequences.
\end{itemize}

\begin{figure*}[t]
\centering
\includegraphics[width=\linewidth]{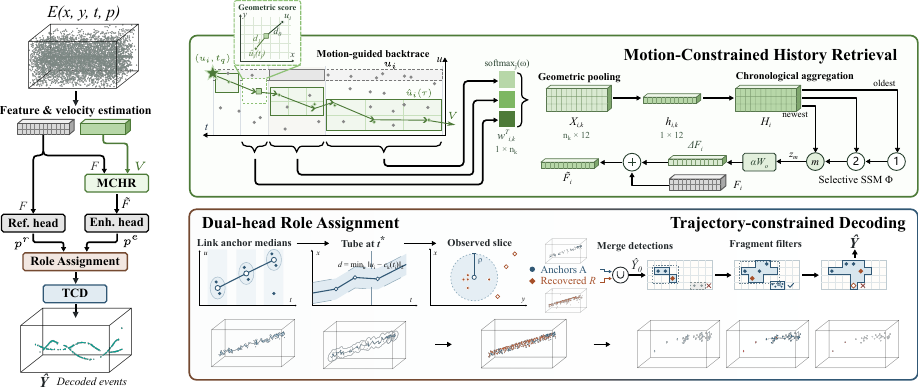}
\caption{Overview of TraCE, including motion-aware feature extraction, Motion-Constrained History Retrieval (MCHR), dual-head role assignment, and Trajectory-Constrained Decoding (TCD). The upper-right panel illustrates history retrieval and aggregation; the lower-right panel illustrates role assignment, trajectory construction, recovery, and filtering. Event clouds show predictions on an EV-UAV clip.}
\label{fig:pipeline}
\end{figure*}

\section{Method}
\label{sec:method}

\subsection{Overview}
\label{sec:overview}

Given an event stream $\mathcal E=\{e_q=(x_q,y_q,t_q,p_q)\}_{q=1}^{N}$, TraCE predicts a target label for each original event using voxel features. We index occupied spatiotemporal voxels by $i$ and original events by $q$. Figure~\ref{fig:pipeline} shows the backbone, MCHR, dual-head role assignment, and TCD. Both heads' voxel probabilities are mapped to original events before role assignment and decoding.

\subsection{Motion-Aware Backbone}
\label{sec:backbone}

We adopt the sparse motion-aware encoder-decoder of PACT~\cite{Guo2026PACT}. For voxel $i$ at $(\mathbf u_i,t_i)$, it produces a row-vector feature $\mathbf F_i\in\mathbb R^{1\times D}$ and velocity $\mathbf v_i$, with $D=12$. The velocity guides backbone feature transport and MCHR retrieval. The reference head predicts $p_i^{\mathrm r}=g_{\mathrm r}(\mathbf F_i)$; both heads share one backbone evaluation.

\subsection{Motion-Constrained History Retrieval}
\label{sec:mchr}

MCHR constructs a history representation for each query voxel through motion-guided retrieval, geometric pooling, and chronological aggregation.

\paragraph{Motion-guided backtracing.}
For a query at $(\mathbf u_i,t_i)$, the estimated position at an earlier time $\tau$ is
\begin{equation}
  \hat{\mathbf u}_i(\tau)=\mathbf u_i-\mathbf v_i(t_i-\tau), \qquad \tau<t_i.
  \label{eq:backtrace}
\end{equation}
The history is divided into temporal groups. Within each group, we collect occupied voxels from coarse spatial-cell neighborhoods around both the current position $\mathbf u_i$ and the backtraced positions. Voxels are sampled at fixed temporal quantiles within each cell and group. Let $\mathcal S_{i,k}$ denote the resulting candidates for temporal group $k$; every selected voxel satisfies $t_j<t_i$. The current-position neighborhood supplies stationary historical context, while the backtraced neighborhood follows the estimated displacement.

\paragraph{Geometric pooling.}
For each $j\in\mathcal S_{i,k}$, we compute the two distances shown in the geometric-score inset:
\begin{equation}
\begin{aligned}
  d_{ij}^{0} &= \|\mathbf u_j-\mathbf u_i\|_2,\\
  d_{ij}^{1} &= \|\mathbf u_j-\hat{\mathbf u}_i(t_j)\|_2.
\end{aligned}
\label{eq:mchr_distances}
\end{equation}
They measure proximity to the query's current position and to its motion-predicted position at the candidate's timestamp. We combine the two spatial affinities into the score
\begin{equation}
  \omega_{ij}=\log\!\left[
  e^{-(d_{ij}^{0})^2/(2\sigma^2)}
  +e^{-(d_{ij}^{1})^2/(2\sigma^2)}\right],
  \label{eq:mchr_geometry}
\end{equation}
where $\sigma$ is the spatial scale. Scores are normalized within each temporal group:
\begin{equation}
  w_{ij}=\frac{\exp(\omega_{ij})}
  {\sum_{l\in\mathcal S_{i,k}}\exp(\omega_{il})}.
  \label{eq:mchr_weights}
\end{equation}
Thus, a candidate can receive weight through either its stationary or its motion-aligned spatial affinity.

Let $\mathbf X_{i,k}\in\mathbb R^{n_k\times D}$ contain the selected feature rows, where $n_k=|\mathcal S_{i,k}|$, and let $\mathbf w_{i,k}\in\mathbb R^{n_k}$ contain their weights. The pooled history token is
\begin{equation}
  \mathbf h_{i,k}
  =\sum_{j\in\mathcal S_{i,k}}w_{ij}\mathbf F_j
  =\mathbf w_{i,k}^{T}\mathbf X_{i,k}.
  \label{eq:mchr_pool}
\end{equation}
The token has shape $1\times D$. Empty groups contribute no token.

\paragraph{Chronological aggregation.}
The $m$ non-empty tokens are ordered from oldest to newest and stacked into $\mathbf H_i\in\mathbb R^{m\times D}$. A selective state-space sequence mixer $\Phi$~\cite{Wu2026PointEvent,Gu2023Mamba} processes them in that order. Let $\mathbf z_m\in\mathbb R^{1\times D}$ be its output at the final token. The output projection produces a residual that is added to the query feature:
\begin{equation}
\begin{aligned}
  \Delta\mathbf F_i &= \alpha\mathbf z_m\mathbf W_{\mathrm o},\\
  \tilde{\mathbf F}_i &= \mathbf F_i+\Delta\mathbf F_i.
\end{aligned}
  \label{eq:mchr_residual}
\end{equation}
Here $\mathbf W_{\mathrm o}\in\mathbb R^{D\times D}$ is the output projection and $\alpha$ is a learnable residual scale. If no history is retrieved, we set $\tilde{\mathbf F}_i=\mathbf F_i$.

\subsection{Dual-Head Role Assignment}
\label{sec:roles}

The enhanced head predicts $p_i^{\mathrm e}=g_{\mathrm e}(\tilde{\mathbf F}_i)$. Before decoding, both voxel probabilities are copied to their original events. Let $\nu(q)$ be the voxel containing event $q$. Its two scores are
\begin{equation}
  s_q^{\mathrm r}=p_{\nu(q)}^{\mathrm r},\qquad
  s_q^{\mathrm e}=p_{\nu(q)}^{\mathrm e}.
  \label{eq:event_scores}
\end{equation}
All subsequent sets contain original-event indices, and their geometry uses the original positions $\mathbf u_q=(x_q,y_q)$ and timestamps $t_q$.

We assign anchors and recovery candidates using thresholds $\tau_\ell=0.004$ and $\tau_h=0.9$:
\begin{align}
  \mathcal A &= \{q:s_q^{\mathrm r}\ge\tau_h\ \text{and}\ s_q^{\mathrm e}\ge\tau_h\},
  \label{eq:anchors}\\
  \mathcal C &= \{q\notin\mathcal A:s_q^{\mathrm e}\ge\tau_\ell\}.
  \label{eq:candidates}
\end{align}
An anchor requires agreement between the two heads. A candidate is a non-anchor event retained by the enhanced head; this includes events with high enhanced-head scores whose reference scores do not reach $\tau_h$. TCD constructs trajectories from $\mathcal A$ and tests $\mathcal C$ against those trajectories. Candidate events do not determine the trajectory nodes or links.

\subsection{Trajectory-Constrained Decoding}
\label{sec:tcd}

TCD takes the event positions, timestamps, scores, and role sets as input. It has no learned parameters. The predicted velocities guide MCHR; TCD derives its trajectories from the spatial and temporal arrangement of anchors. Anchor construction uses $1$-ms bins, and $\bar t_q$ denotes the time of the bin containing event $q$. The decoding steps follow the lower-right panel of Figure~\ref{fig:pipeline}.

\paragraph{Linking anchor medians.}
Within each temporal bin, anchors are grouped by spatial single linkage with radius $r_c$. Each group becomes a node at the coordinate-wise median of its event positions. Denote a node by its median $\boldsymbol\mu_a$, bin time $\tau_a$, and anchor-event count $n_a$. For each future bin within a maximum gap $\Delta_{\max}$, the node is linked to the nearest node in that bin when
\begin{equation}
\begin{aligned}
  \|\boldsymbol\mu_b-\boldsymbol\mu_a\|_2
    &\le\delta_0+\bar v(\tau_b-\tau_a),\\
  0<\tau_b-\tau_a&\le\Delta_{\max}.
\end{aligned}
\label{eq:tcd_link}
\end{equation}
Here $\delta_0$ and $\bar v$ specify a fixed displacement tolerance. The coefficient $\bar v$ is separate from the backbone's predicted velocity $\mathbf v_i$.

Connected components of the link graph define local trajectories. A trajectory can support recovery only if it meets minimum anchor-event and occupied-bin counts. For each supported trajectory $k$, the center $\mathbf c_k(t)$ at an occupied bin is the event-count-weighted mean of its node medians. Centers are linearly interpolated across gaps of at most $\Delta_{\max}$. Let $\mathcal D_k$ denote the occupied and interpolated times covered by this trajectory.

\paragraph{Trajectory tubes and candidate recovery.}
At an event's bin time, the trajectory centers define the cross-sections of the spatial tubes shown in the main figure. For candidate $q$, the distance to the closest covering trajectory is
\begin{equation}
  d_q=\min_{k:\bar t_q\in\mathcal D_k}
       \|\mathbf u_q-\mathbf c_k(\bar t_q)\|_2.
  \label{eq:tcd_distance}
\end{equation}
We set $d_q=+\infty$ when no trajectory covers $\bar t_q$. With tube radius $\rho$, recovery and detection merging are
\begin{equation}
\begin{aligned}
  \mathcal R &= \{q\in\mathcal C:d_q<\rho\},\\
  \hat{\mathcal Y}_0 &= \mathcal A\cup\mathcal R.
\end{aligned}
\label{eq:tcd_recovery}
\end{equation}
Only supported trajectories participate in the distance test. The anchor set is included in the merge before fragment filtering.

\paragraph{Fragment filtering.}
A spatiotemporal component filter removes isolated fragments and recovered events far from their anchor cores. Detailed component-linking and retention rules are provided in the \hyperref[app:trace_filtering]{supplementary material}. Denoting this filter by $\mathcal F$, the final event set and binary predictions are
\begin{equation}
  \hat{\mathcal Y}=\mathcal F(\hat{\mathcal Y}_0),\qquad
  \hat y_q=\mathbf 1[q\in\hat{\mathcal Y}].
  \label{eq:tcd_output}
\end{equation}

% Experimental floats queued early for page-top placement.
\begin{table*}[!t]
    \centering
    \small
    \setlength{\tabcolsep}{4pt}
    \caption{Comparison on the standard and reversed EV-UAV splits.
    IoU, Precision, and Recall pool all evaluated events.
    $P_d^{\mathrm{1pt}}$, $P_d^{25\%}$, and $P_d^{50\%}$ use 50-ms target-instance windows with the indicated event-coverage criteria.
    All metrics are percentages except $F_a$, reported in units of $10^{-6}$.
    Bold marks the best result within each split.}
    \label{tab:evuav_comparison}
    \begin{tabular}{@{}llrrrrrrr@{}}
        \toprule
        \textbf{Method}
        & \textbf{Publication}
        & IoU $\uparrow$
        & Precision $\uparrow$
        & Recall $\uparrow$
        & $F_a$ $\downarrow$
        & $P_d^{\mathrm{1pt}}$ $\uparrow$
        & $P_d^{25\%}$ $\uparrow$
        & $P_d^{50\%}$ $\uparrow$ \\
        \midrule
        \multicolumn{9}{c}{\textit{Standard split ($99\rightarrow24$)}} \\
        \midrule
        YOLOv10-S~\cite{Wang2024YOLOv10} & NeurIPS'24
        & 25.52 & 84.52 & 26.77 & 17.539 & 13.91 & 13.85 & 13.64 \\
        EV-SpSegNet~\cite{Chen2025EVUAV}$^{*}$ & ICCV'25
        & 32.23 & 34.93 & 80.63 & 227.861 & 91.04 & 87.54 & 81.51 \\
        SpTopoNet~\cite{He2026SpTopoNet}$^{\dagger}$ & CVPR'26
        & 46.04 & 66.09 & 60.28 & 37.986 & 69.45 & 63.13 & 51.45 \\
        KPConv~\cite{Thomas2019KPConv} & ICCV'19
        & 66.42 & 92.05 & 70.47 & 10.772 & 81.28 & 79.59 & 76.56 \\
        PACT~\cite{Guo2026PACT}$^{*}$ & ECCV'26
        & 73.38 & 83.93 & 85.37 & 22.223 & 92.97 & 91.82 & 90.22 \\
        PointEvent~\cite{Wu2026PointEvent} & arXiv'26
        & 79.02 & 91.01 & 85.71 & 14.288 & 91.12 & 91.10 & 91.04 \\
        \textbf{TraCE} (Ours) & --
        & \textbf{89.61} & \textbf{94.59} & \textbf{94.45}
        & \textbf{8.656}
        & \textbf{93.75} & \textbf{93.29} & \textbf{91.44} \\
        \midrule
        \multicolumn{9}{c}{\textit{Reversed split ($24\rightarrow99$)}} \\
        \midrule
        YOLOv10-S & NeurIPS'24
        & 12.69 & 72.60 & 13.33 & \textbf{0.925} & 6.49 & 6.48 & 6.38 \\
        EV-SpSegNet & ICCV'25
        & 24.05 & 29.37 & 57.01 & 39.771 & 59.78 & 52.28 & 40.67 \\
        SpTopoNet$^{\dagger}$ & CVPR'26
        & 25.70 & 89.26 & 26.52 & 2.579 & 31.15 & 20.15 & 11.03 \\
        KPConv & ICCV'19
        & 36.44 & 48.79 & 59.02 & 71.457 & 70.49 & 66.11 & 60.16 \\
        PACT & ECCV'26
        & 39.89 & 46.85 & 72.86 & 15.306 & 80.97 & 78.77 & 72.97 \\
        PointEvent & arXiv'26
        & 55.99 & 68.56 & 75.33 & 38.554 & 80.96 & 80.41 & 78.95 \\
        \textbf{TraCE} (Ours) & --
        & \textbf{77.86} & \textbf{92.55} & \textbf{83.07}
        & 6.100
        & \textbf{82.46} & \textbf{81.77} & \textbf{79.52} \\
        \bottomrule
    \end{tabular}
    \vspace{2pt}
    \begin{minipage}{\textwidth}
        \footnotesize
        $^{*}$Released checkpoint.
        $^{\dagger}$Our reimplementation of SpTopoNet for both splits.
    \end{minipage}
\end{table*}

\begin{figure*}[!t]
    \centering
    \includegraphics[width=\linewidth]{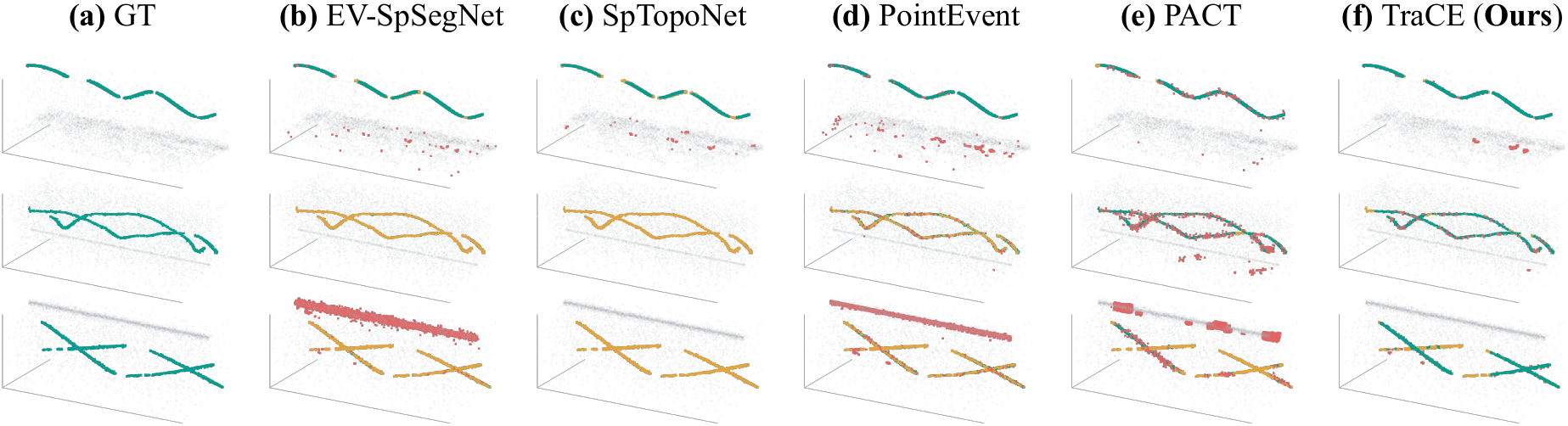}
    \caption{Qualitative comparison on EV-UAV. Each row shows the same event-stream region.
    Ground-truth target events are green in (a); prediction columns use green, red, and orange for true positives, false positives, and false negatives.
    Light gray shows background context. SpTopoNet uses our reimplementation.}
    \label{fig:qualitative_comparison}
\end{figure*}

\subsection{Training and Inference}
\label{sec:training}

Training uses two 50-epoch stages. We first train the backbone, reference head, and velocity estimator jointly from scratch. We then freeze them and train MCHR and the enhanced head, initialized from the reference head with a zero-initialized history residual. Both stages use class-balanced binary cross-entropy and soft Tversky loss on original events; the first adds velocity supervision. Checkpoints are selected by validation IoU after TCD, which remains fixed and receives no gradients. Full training settings are provided in the \hyperref[app:protocols]{supplementary material}.
At inference, both heads share one backbone pass, followed by event-level TCD.

\section{Experiments}

\subsection{Experimental Setup}

\paragraph{Dataset.}
We evaluate on EV-UAV~\cite{Chen2025EVUAV}, which contains 147 event sequences captured by a stationary DAVIS346 camera at a resolution of $346\times260$.
The average target size is $6.8\times5.4$ pixels.
The standard split contains 99 training, 24 validation, and 24 test sequences.
We also evaluate the reversed split by exchanging the training and test partitions, yielding a 24/24/99 split.
This protocol changes both the training-set size and the evaluated sequences.

\begin{table*}[!t]
    \centering
    \small
    \setlength{\tabcolsep}{4pt}
    \caption{Ablation of MCHR and TCD on EV-UAV.
    Results are means over five random seeds.
    Check marks indicate enabled modules.
    Predictions without TCD use a threshold of 0.5.
    IoU, Precision, and Recall are percentages; $F_a$ is in units of $10^{-6}$.
    Bold marks the best result within each split.}
    \label{tab:trace_module_ablation}
    \begin{tabular}{ccrrrrrrrr}
        \toprule
        & &
        \multicolumn{4}{c}{Standard: $99\rightarrow24$} &
        \multicolumn{4}{c}{Reversed: $24\rightarrow99$} \\
        \cmidrule(lr){3-6}
        \cmidrule(lr){7-10}
        MCHR & TCD
        & IoU $\uparrow$ & Precision $\uparrow$ & Recall $\uparrow$ & $F_a$ $\downarrow$
        & IoU $\uparrow$ & Precision $\uparrow$ & Recall $\uparrow$ & $F_a$ $\downarrow$ \\
        \midrule
        -- & --
        & 72.55 & 76.42 & 88.40 & 50.259
        & 41.56 & 52.82 & 71.66 & 94.727 \\
        $\checkmark$ & --
        & 83.77 & 85.61 & \textbf{97.88} & 36.096
        & 68.32 & 76.58 & \textbf{85.44} & 60.347 \\
        -- & $\checkmark$
        & 81.22 & 87.75 & 91.64 & 28.542
        & 70.31 & 90.33 & 74.19 & 31.145 \\
        $\checkmark$ & $\checkmark$
        & \textbf{86.91} & \textbf{93.49} & 92.91 & \textbf{10.742}
        & \textbf{78.03} & \textbf{92.41} & 85.38 & \textbf{7.891} \\
        \bottomrule
    \end{tabular}
\end{table*}

\paragraph{Metrics.}
We compute event-level IoU, Precision, and Recall by pooling true positives, false positives, and false negatives over all original events in the evaluated sequences.
Raw classification scores are thresholded at 0.5, whereas TraCE is evaluated using its final TCD predictions.
We also report detection probability ($P_d$) and false alarms ($F_a$) using 50-ms windows.
$P_d$ measures the fraction of target-instance windows with at least one, 25\%, or 50\% of their target events detected.
$F_a$ counts eight-connected false-positive components, normalized by sensor area and the total number of windows.
Detailed metric definitions are provided in the \hyperref[app:metrics]{supplementary material}.

\subsection{Implementation Details}
\label{sec:trace_impl}

Events are voxelized at 1 pixel and 1 ms.
We use PACT's four-level sparse backbone with 12 finest-level channels~\cite{Guo2026PACT}.
The same retrieval and decoding settings are used under both evaluation protocols.
Both training stages use Adam with an initial learning rate of $10^{-3}$ and mini-batches of two training segments.
Table~\ref{tab:trace_module_ablation} reports means over five random seeds; other TraCE results use random seed 37.
Training configurations, checkpoint selection, and parameter settings are provided in the \hyperref[app:protocols]{supplementary material}.

\subsection{Comparison with Other Methods}

\paragraph{Standard evaluation.}
Table~\ref{tab:evuav_comparison} compares TraCE with existing methods under the standard and reversed EV-UAV splits.
Under the standard split, TraCE achieves 89.61\% IoU, exceeding the strongest competing method, PointEvent, by 10.59 percentage points.
It also achieves the highest Precision and Recall, at 94.59\% and 94.45\%, respectively, together with the lowest false-alarm rate of $8.656\times10^{-6}$.
Compared with PointEvent, Precision improves by 3.58 points and Recall by 8.74 points.
These improvements indicate more complete recovery of target events alongside stronger rejection of background activity.

\paragraph{Reversed evaluation.}
When trained on the original 24 test sequences and evaluated on the original 99 training sequences, TraCE achieves 77.86\% IoU, outperforming PointEvent by 21.87 percentage points.
Its Precision and Recall reach 92.55\% and 83.07\%, improving over PointEvent by 23.99 and 7.74 points, respectively.
TraCE therefore maintains its advantage under the alternative partition, which provides fewer training sequences and changes the evaluated scenes.
Although YOLOv10-S and SpTopoNet report lower false-alarm rates in this setting, their recalls are only 13.33\% and 26.52\%.
TraCE achieves a stronger balance between target coverage and background rejection, as reflected in its higher IoU.

\paragraph{Qualitative comparison.}
Figure~\ref{fig:qualitative_comparison} compares event-level predictions on three EV-UAV examples.
In the first, TraCE retains the main target trace with fewer scattered false positives than EV-SpSegNet and PointEvent.
In the second and third, EV-SpSegNet, our SpTopoNet reimplementation, and PointEvent miss large portions of the traces.
PACT retains more target events but also produces false-positive fragments.
TraCE recovers more complete traces with less background activity.
In the third example, it largely removes the false-positive band from EV-SpSegNet and PointEvent while retaining more intersecting target traces.

\paragraph{Computational cost.}
TraCE uses 0.71M parameters (0.02M added to PACT) and takes 1053.64 ms per sequence, compared with PACT's 0.69M and 716.56 ms. PointEvent uses 0.06M parameters and takes 93.94 ms per sequence. The full comparison and timing protocol are provided in the \hyperref[app:efficiency]{supplementary material}.

\subsection{Ablation Study}

\begin{figure*}[!t]
    \centering
    % Replace the two head labels in LaTeX; keep the source PDF unchanged.
    \begingroup
    \setlength{\unitlength}{1bp}%
    \resizebox{\linewidth}{!}{%
        \begin{picture}(430,132)
            \put(0,0){\includegraphics[width=430bp]{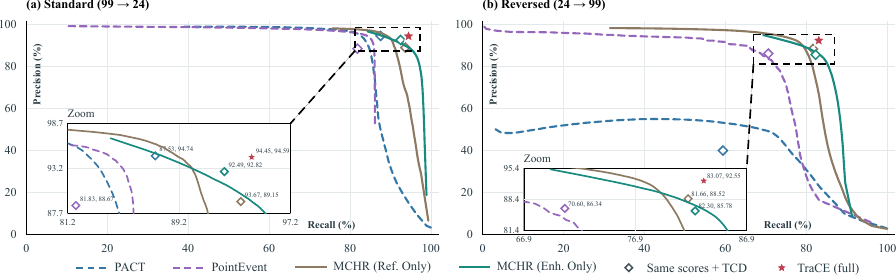}}
            \put(159,0){\color{white}\rule{49bp}{9bp}}
            \put(237,0){\color{white}\rule{63bp}{9bp}}
            \put(160.037236,2.068097){\normalfont\fontsize{6.003196bp}{6.011451bp}\selectfont Reference head}
            \put(238.469848,2.068094){\normalfont\fontsize{6.003196bp}{6.011451bp}\selectfont Enhanced head (MCHR)}
        \end{picture}%
    }
    \endgroup
    \caption{Precision-recall curves and decoded operating points on EV-UAV.
    Curves sweep classification thresholds.
    Hollow diamonds mark TCD outputs for each score source; red stars mark TraCE outputs.
    Insets enlarge the dashed regions.}
    \label{fig:tcd_pr}
\end{figure*}
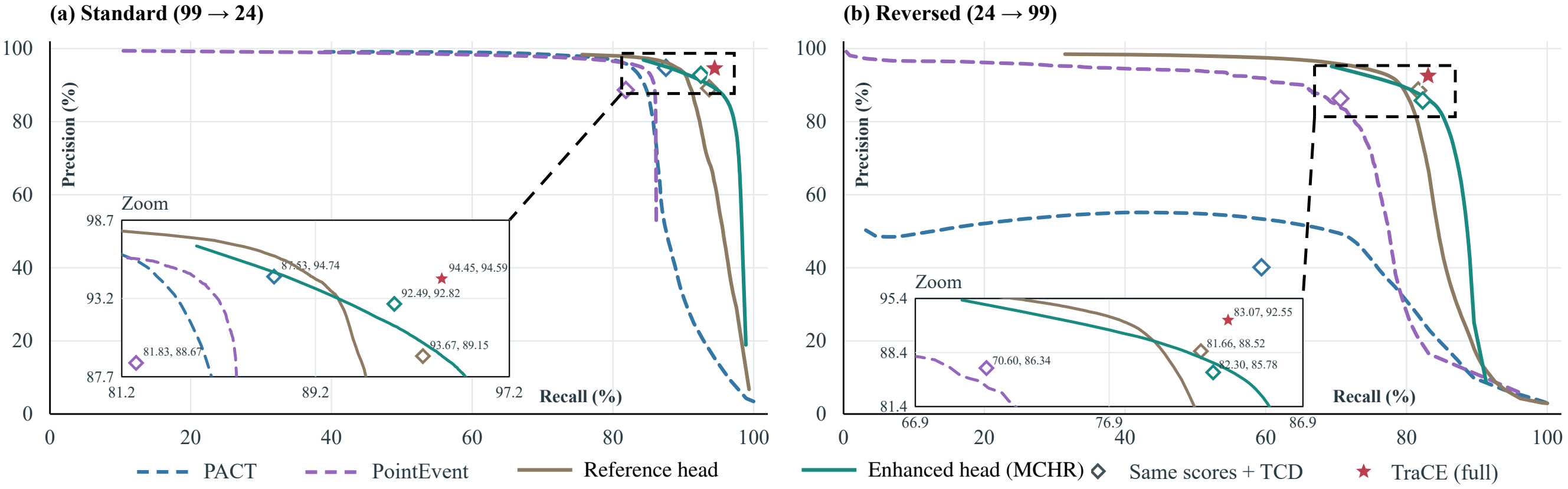

Table~\ref{tab:trace_module_ablation} evaluates MCHR and TCD individually and jointly.
In the module ablation, TCD comprises dual-head role assignment, trajectory construction, candidate recovery, and fragment filtering.
With TCD disabled, predictions are obtained by thresholding the trained head's scores at 0.5.
Within each protocol, all variants share the same frozen backbone and train a copied classification head for 50 epochs with or without MCHR, using the same validation-based checkpoint selection procedure.
The trained head in the variant without MCHR is distinct from the frozen reference head used in Figure~\ref{fig:tcd_pr} and Table~\ref{tab:tcd_controls}.

\paragraph{Effect of MCHR.}
Without TCD, MCHR improves mean IoU by 11.22 and 26.76 points under the standard and reversed splits, respectively.
Recall increases by 9.48 and 13.78 percentage points, respectively, while Precision also improves and false alarms decrease.
Historical feature retrieval therefore improves event discrimination before trajectory-constrained decoding is applied.

\paragraph{Effect of TCD.}
Without MCHR, TCD improves mean IoU by 8.67 and 28.75 points under the standard and reversed splits, respectively.
Precision increases from 76.42\% to 87.75\% and from 52.82\% to 90.33\%, accompanied by lower false-alarm rates.
Recall also increases by 3.24 and 2.53 points.

\paragraph{Joint effect.}
Combining both modules achieves the highest IoU and Precision and the lowest false-alarm rate under both protocols.
Relative to TCD alone, MCHR adds 5.69 and 7.72 mean IoU points.
Under the standard split, Precision rises from 87.75\% to 93.49\% and Recall from 91.64\% to 92.91\%.
Under the reversed split, Recall increases from 74.19\% to 85.38\%, while Precision improves to 92.41\%.
Conversely, applying TCD to the MCHR-enhanced predictions increases Precision by 7.88 and 15.83 points, with Recall decreasing by 4.97 and 0.06 points.
The two modules jointly improve target coverage and background rejection.

\subsection{Mechanism Analysis}
\label{sec:tcd_analysis}

\begin{table*}[!t]
\centering
\begin{minipage}[t]{0.48\textwidth}
\centering
    \small
    \setlength{\tabcolsep}{3.5pt}
    \caption{Step-wise TCD decomposition on TraCE scores (\%).
    P/R: Precision/Recall; bold: best result per metric and split.}
    \label{tab:tcd_stages}
    \begin{tabular}{@{}llrrr@{}}
        \toprule
        Protocol & Decision rule & P $\uparrow$ & R $\uparrow$ & IoU $\uparrow$ \\
        \midrule
        \multirow{4}{*}{Standard}
        & Threshold 0.5
        & 83.15 & \textbf{97.26} & 81.24 \\
        & Anchors only
        & \textbf{94.84} & 89.86 & 85.67 \\
        & + Trajectory recovery
        & 94.16 & 94.63 & 89.39 \\
        & + Filtering
        & 94.59 & 94.45 & \textbf{89.61} \\
        \midrule
        \multirow{4}{*}{Reversed}
        & Threshold 0.5
        & 77.28 & \textbf{86.74} & 69.12 \\
        & Anchors only
        & \textbf{93.19} & 77.56 & 73.40 \\
        & + Trajectory recovery
        & 91.94 & 83.30 & 77.63 \\
        & + Filtering
        & 92.55 & 83.07 & \textbf{77.86} \\
        \bottomrule
    \end{tabular}
\end{minipage}\hfill
\begin{minipage}[t]{0.48\textwidth}
\centering
    \small
    \setlength{\tabcolsep}{3.5pt}
    \caption{Event-level IoU (\%) of density filtering, seeded hysteresis, and TCD across score sources.}
    \label{tab:tcd_controls}
    \begin{tabular}{@{}llrrr@{}}
        \toprule
        Protocol & Score source & Density & Hyst. & TCD \\
        \midrule
        \multirow{3}{*}{Standard}
        & PointEvent & 66.45 & 63.71 & \textbf{74.08} \\
        & Reference head & 79.37 & 76.57 & \textbf{84.08} \\
        & TraCE & 87.72 & 80.68 & \textbf{89.61} \\
        \midrule
        \multirow{3}{*}{Reversed}
        & PointEvent & 61.17 & 51.32 & \textbf{63.50} \\
        & Reference head & 60.29 & 46.87 & \textbf{73.84} \\
        & TraCE & 68.07 & 59.06 & \textbf{77.86} \\
        \bottomrule
    \end{tabular}
\end{minipage}
\end{table*}

\begin{table*}[!t]
    \centering
    \small
    \setlength{\tabcolsep}{5pt}
    \caption{Anchor selection with matched per-sequence anchor counts.
    IoU, Precision, and Recall are percentages; $F_a$ is in units of $10^{-6}$.}
    \label{tab:trace_anchor_selection}
    \begin{tabular}{@{}llrrrrrr@{}}
        \toprule
        & & \multicolumn{2}{c}{Anchors}
        & \multicolumn{4}{c}{Final detections} \\
        \cmidrule(lr){3-4}
        \cmidrule(lr){5-8}
        Protocol & Anchor selection
        & Precision $\uparrow$ & Recall $\uparrow$
        & IoU $\uparrow$ & Precision $\uparrow$
        & Recall $\uparrow$ & $F_a$ $\downarrow$ \\
        \midrule
        \multirow{3}{*}{Standard}
        & Reference top-$K_s$
        & 90.10 & 85.37
        & 86.39 & 92.80 & 92.60 & 15.734 \\
        & Enhanced top-$K_s$
        & 91.65 & 86.84
        & 87.35 & 93.40 & 93.10 & 13.286 \\
        & Dual-head agreement (TraCE)
        & 94.84 & 89.86
        & 89.61 & 94.59 & 94.45 & 8.656 \\
        \midrule
        \multirow{3}{*}{Reversed}
        & Reference top-$K_s$
        & 87.10 & 72.49
        & 73.28 & 89.40 & 80.25 & 13.748 \\
        & Enhanced top-$K_s$
        & 89.05 & 74.11
        & 74.77 & 90.55 & 81.10 & 10.925 \\
        & Dual-head agreement (TraCE)
        & 93.19 & 77.56
        & 77.86 & 92.55 & 83.07 & 6.100 \\
        \bottomrule
    \end{tabular}
\end{table*}

We analyze score discrimination, trajectory recovery, anchor selection, and motion-guided retrieval.

\paragraph{Historical evidence and trajectory-constrained decisions.}
Figure~\ref{fig:tcd_pr} compares classification-threshold sweeps for PACT, PointEvent, and both heads with decoded operating points.
The enhanced head improves the high-recall precision-recall trade-off, especially under the reversed split.
Full TraCE reaches 94.59\% precision at 94.45\% recall (standard) and 92.55\% precision at 83.07\% recall (reversed), beyond the measured threshold curves.
The fixed TCD settings yield inconsistent gains relative to individual score sources' threshold curves, while complete TraCE achieves a better precision-recall balance than either head decoded independently.
Together with Table~\ref{tab:tcd_stages}, these results support dual-head agreement for establishing trajectories and geometric consistency for admitting weaker candidates.

\paragraph{Step-wise effects of TCD.}
Table~\ref{tab:tcd_stages} decomposes TCD. Under the standard/reversed splits, anchors reach 94.84\%/93.19\% precision and 89.86\%/77.56\% recall. Trajectory recovery gains 4.77/5.74 recall points and 3.72/4.23 IoU points at a precision cost below 1.3 points. Filtering removes residual fragments, adding about 0.2 IoU points. About 94\% of recovered target events score between 0.5 and 0.9; recovery precision is 83.1\%/77.8\%. These events would be discarded by a threshold of 0.9.

\paragraph{Comparison with trajectory-free decoders.}
Table~\ref{tab:tcd_controls} compares TCD with density filtering and seeded hysteresis. Density filtering retains events scoring at least 0.5 in sufficiently large spatiotemporal components; seeded hysteresis retains anchor-connected candidates. For TraCE, both controls share TCD's dual-head scores, making anchor agreement available to seeded hysteresis. Controls are tuned on validation for each score source; TCD settings remain fixed. TCD achieves the highest IoU in all six comparisons, exceeding density filtering by 1.89/9.79 points for complete TraCE and 4.71/13.55 points for the reference head (standard/reversed).

\paragraph{Anchor reliability at a matched selection budget.}
Table~\ref{tab:trace_anchor_selection} matches per-sequence anchor counts using frozen dual-head predictions and a fixed recovery-candidate pool. Each single-head control selects its top-$K_s$ candidates, matching the agreement count for sequence $s$. Candidate scores, trajectory parameters, and non-anchor score-dependent filtering rules remain fixed. Compared with enhanced-head selection, agreement improves anchor precision by 3.19/4.14 points and final IoU by 2.26/3.09 points (standard/reversed), with higher final precision and recall and fewer false alarms.

\paragraph{Motion guidance versus stationary history retrieval.}
We compare motion-guided retrieval with a stationary variant that sets the retrieval velocity to zero.
Both variants share the frozen backbone, history window, neighborhood configuration, aggregation structure, training budget, and checkpoint selection.
Motion guidance increases raw IoU from 77.33\% to 81.24\% under the standard split and from 60.17\% to 69.12\% under the reversed split, gains of 3.91 and 8.95 percentage points.
After TCD, IoU increases from 87.20\% to 89.61\% and from 73.74\% to 77.86\%, retaining gains of 2.41 and 4.12 points, respectively.
Stationary retrieval repeatedly samples the same spatial neighborhood across the history window.
Backtracing shifts the neighborhood toward the query's estimated earlier locations, aligning historical evidence with the target's motion.
The improvements before and after decoding connect this motion-guided correspondence to stronger event discrimination and more accurate final predictions.
The full comparison is provided in the \hyperref[app:motion_retrieval]{supplementary material}.

\section{Conclusion}

We presented TraCE, a trajectory-centric framework for event-based tiny object detection.
MCHR integrates motion-aligned historical features into current representations.
Within TCD, dual-head role assignment selects reliable anchors and a broader candidate set.
Anchor-supported trajectories then guide candidate recovery, followed by fragment filtering.
This design separates the evidence used to establish a trajectory from the events assigned to it.

TraCE achieves 89.61\% and 77.86\% IoU on the standard and reversed EV-UAV splits.
The reversed evaluation demonstrates the combined design with fewer training sequences and a different set of test scenes.
Module ablations show complementary contributions from historical retrieval and trajectory-constrained decoding.
Mechanism analyses link the improvements to motion-guided correspondence, reliable anchor selection, and recovery along trajectories.
At matched anchor counts, dual-head agreement improves anchor precision and final IoU over single-head selection.
The measured precision-recall curves and trajectory-free controls support using anchor-defined geometry in final event assignment.
These findings support separate trajectory construction and event admission for recovering tiny targets from sparse events.

\clearpage
\pdfbookmark[1]{References}{references}
{\fontsize{8.4}{9.8}\selectfont
  \setlength{\bibsep}{0pt}

}

\clearpage
\appendix
\setcounter{page}{1}
\renewcommand{\thepage}{S\arabic{page}}
\setcounter{table}{0}
\renewcommand{\thetable}{S\arabic{table}}
\renewcommand{\theHtable}{supp.\arabic{table}}
\setcounter{figure}{0}
\renewcommand{\thefigure}{S\arabic{figure}}
\renewcommand{\theHfigure}{supp.\arabic{figure}}
\setcounter{equation}{0}
\renewcommand{\theequation}{S\arabic{equation}}
\renewcommand{\theHequation}{supp.\arabic{equation}}
\maketitlesupplementary

% Continuous native two-column float placement.
\setcounter{topnumber}{4}
\setcounter{bottomnumber}{3}
\setcounter{totalnumber}{8}
\setcounter{dbltopnumber}{4}
\setcounter{dblbotnumber}{3}
\renewcommand{\topfraction}{0.95}
\renewcommand{\bottomfraction}{0.95}
\renewcommand{\textfraction}{0.05}
\renewcommand{\floatpagefraction}{0.75}
\renewcommand{\dbltopfraction}{0.95}
\renewcommand{\dblfloatpagefraction}{0.75}
\setlength{\textfloatsep}{10pt plus 2pt minus 2pt}
\setlength{\dbltextfloatsep}{10pt plus 2pt minus 2pt}
\setlength{\floatsep}{8pt plus 2pt minus 2pt}
\setlength{\dblfloatsep}{8pt plus 2pt minus 2pt}
\raggedbottom

%==============================================================================
\section{Algorithmic Details of MCHR and TCD}
\label{app:algo_details}
%==============================================================================

Table~\ref{tab:trace_impl_params} lists the retrieval and decoding parameters used on both splits for the method in Secs.~\ref{sec:mchr}--\ref{sec:tcd} of the main paper.

\paragraph{Motion-constrained history retrieval.}
Following the backtracing formulation in Eq.~\eqref{eq:backtrace} of the main paper, we divide the history into four non-overlapping temporal groups (Table~\ref{tab:trace_impl_params}). Within each group, a query voxel searches two $3\times3$ coarse-cell neighborhoods ($8\times8$ pixels per cell), one centered at its current position $\mathbf{u}_i$ and one centered at the backtraced position $\hat{\mathbf{u}}_i(\tau)$, evaluated at the midpoint of each time bucket overlapping the group. Within each cell and temporal group, we sample at most two occupied voxels at fixed temporal quantiles, using only voxels that strictly precede the query ($t_j < t_i$).

Geometric affinity pooling and chronological aggregation follow Eqs.~\eqref{eq:mchr_distances}--\eqref{eq:mchr_residual} of the main paper and use the selective state-space layer of PointEvent~\cite{Wu2026PointEvent,Gu2023Mamba}. We zero-initialize the output projection $\mathbf{W}_o$ and initialize the learnable residual scale $\alpha$ to $0.05$. Together with the copied classification head, this initialization makes the enhanced head initially match the reference head. Queries with no retrieved history retain their original backbone features.

\paragraph{Single-array score merge.}
We merge the mapped reference-head score $s_q^{\mathrm r}$ and enhanced-head score $s_q^{\mathrm e}$ (Eq.~\eqref{eq:event_scores} of the main paper) into a scalar score for dual-head role assignment within a single decoding pipeline:
\begin{equation}
  \bar{s}_q =
  \begin{cases}
    s_q^{\mathrm e}, & \text{if } s_q^{\mathrm r} \ge \tau_h,\\
    \min(s_q^{\mathrm e},\, \tau_h^-), & \text{otherwise},
  \end{cases}
  \label{eq:trace_app_merge}
\end{equation}
where $\tau_h^-$ is the largest representable floating-point value strictly below $\tau_h$. Anchors satisfy $\bar{s}_q \ge \tau_h$, and recovery candidates satisfy $\tau_\ell \le \bar{s}_q < \tau_h$. For any representable threshold below $\tau_h$, thresholding $\bar{s}_q$ selects the same events as thresholding $s_q^{\mathrm e}$.

\paragraph{Spatiotemporal fragment filtering.}
\label{app:trace_filtering}
The spatiotemporal filter $\mathcal{F}$ operates on the union of anchors and recovered events, $\hat{\mathcal{Y}}_0 = \mathcal{A} \cup \mathcal{R}$ (Eq.~\eqref{eq:tcd_recovery} of the main paper). Its output is the final prediction $\hat{\mathcal{Y}}$ in Eq.~\eqref{eq:tcd_output}.
\begin{enumerate}
  \item \emph{Component-chain retention.} We partition events in $\hat{\mathcal{Y}}_0$ into $50$\,ms windows, rasterize them onto the sensor grid, and group them into eight-connected spatial components. Each component is linked to the nearest component in the subsequent window if their bounding boxes meet the chain-link distance criterion ($18$\,px). We retain any chain spanning at least two windows. A single-window component is retained only if it meets either the general event-count and occupied-area thresholds ($\ge 12$ events and $\ge 4$ pixels) or the strong-anchor criteria ($\ge 5$ strong anchors with $s_q^{\mathrm e} \ge 0.995$ and $\ge 2$ occupied pixels).
  \item \emph{Anchor-core pruning.} Within each retained component, we discard any recovered event $q \in \mathcal{R}$ whose spatial distance to every anchor in that component exceeds the anchor-core radius ($8$\,px).
\end{enumerate}

\begin{figure*}[!tbp]
\captionsetup{type=table}
\centering
\caption{Fixed MCHR and TCD hyperparameters shared by the standard and reversed EV-UAV protocols.}
\label{tab:trace_impl_params}
\small
\setlength{\tabcolsep}{5pt}
\begin{tabular}{llr}
\toprule
Component & Setting & Value \\
\midrule
\multirow{4}{*}{MCHR}
 & History intervals (oldest to newest)
     & $[33,64]$, $[17,32]$, $[9,16]$, $[1,8]$\,ms ago \\
 & Coarse search cell / max sampled voxels per cell and group
     & $8\times8$\,px / $2$ \\
 & Search neighborhood (current and backtraced)
     & $3\times3$ cells each \\
 & Geometric scale $\sigma$ / residual scale $\alpha$ initialization
     & $8$\,px / $0.05$ \\
\midrule
Role assignment
 & Anchor threshold $\tau_h$ / candidate threshold $\tau_\ell$
     & $0.9$ / $0.004$ \\
\midrule
\multirow{4}{*}{TCD construction}
 & Same-bin grouping radius $r_c$ & $2$\,px \\
 & Maximum linking gap $\Delta_{\max}$ & $16$\,ms \\
 & Linking distance tolerance $\delta_0 + \bar{v}\Delta$ & $(2 + 2\Delta)$\,px \\
 & Minimum anchor events / occupied time bins & $4$ / $2$ \\
\midrule
TCD recovery
 & Trajectory tube radius $\rho$ & $5.5$\,px \\
\midrule
\multirow{4}{*}{TCD filtering}
 & Temporal window / chain-link distance & $50$\,ms / $18$\,px \\
 & Isolated-window min.\ events / occupied area & $12$ / $4$\,pixels \\
 & Strong-anchor score / min.\ events / occupied area & $0.995$ / $5$ / $2$\,pixels \\
 & Recovered-event anchor-core radius & $8$\,px \\
\bottomrule
\end{tabular}
\end{figure*}

%==============================================================================
\section{Training and Evaluation Protocols}
\label{app:protocols}
%==============================================================================

\paragraph{Voxelization and architecture.}
We voxelize input events at $1$\,px $\times 1$\,ms and average the normalized event attributes $(x, y, t, p)$ within each occupied voxel. Voxel-level predictions are mapped back to all original events in recording order for loss computation and evaluation. We use PACT's four-level sparse convolutional backbone~\cite{Guo2026PACT} with $12$ finest-level channels and a velocity head bounded to $5$\,px/ms. Its motion-prior and feature-alignment scales are fixed to $0.5$ and $1.0$, respectively. TraCE adds MCHR and a copied linear classification head, introducing $0.02$\,M trainable parameters in Stage~2.

\paragraph{Training data and two-stage optimization.}
We segment training sequences chronologically into windows of $100{,}000$ events with $32$\,ms temporal overlap. We retain all recorded events, add no synthetic noise, and shuffle the training segments at each epoch. We evaluate each validation and test sequence in full.

Training uses two $50$-epoch stages:
\begin{itemize}
  \item \emph{Stage 1:} We jointly train the backbone, reference head, and velocity estimator from scratch.
  \item \emph{Stage 2:} We freeze the selected Stage-1 model, including its normalization statistics, and detach the retrieved backbone features and velocities. We optimize only MCHR and the enhanced head, which is initialized from the reference head.
\end{itemize}

\paragraph{Loss functions.}
Both stages supervise original-event predictions with class-balanced binary cross-entropy and soft Tversky loss:
\begin{equation}
  \mathcal{L}_{\mathrm{seg}}
  = 0.7\,\mathcal{L}_{\mathrm{balBCE}}
  + 0.3\bigl(1 - \mathrm{TI}_{0.3,0.7}\bigr),
  \label{eq:trace_exp_loss}
\end{equation}
where $\mathcal{L}_{\mathrm{balBCE}}$ assigns equal weight to the mean foreground and background losses ($1/2$ each). An absent class contributes zero. The Tversky index $\mathrm{TI}_{0.3,0.7}$ weights false positives by $0.3$ and false negatives by $0.7$, with smoothing $\epsilon = 10^{-6}$ and probabilities clipped to $[10^{-6}, 1-10^{-6}]$. The stage objectives are
\begin{equation}
\begin{aligned}
  \mathcal{L}_1 &= 0.7\,\mathcal{L}_{\mathrm{seg}}(s^{\mathrm r}, y) + \lambda_v(e)\,\mathcal{L}_{\mathrm{vel}},\\
  \mathcal{L}_2 &= 0.7\,\mathcal{L}_{\mathrm{seg}}(s^{\mathrm e}, y),
\end{aligned}
\label{eq:trace_stage_losses}
\end{equation}
where $e$ is the epoch index. For velocity supervision $\mathcal{L}_{\mathrm{vel}}$, we define each target center as the coordinate-wise median of the foreground instance's finest-level voxels in a $1$\,ms bin. We obtain velocity targets from consecutive center positions and exclude multi-instance voxels and speeds above $8$\,px/ms. The velocity loss sums cosine direction error for target speeds $> 10^{-3}$ and Smooth-$L_1$ speed error weighted by $0.1$. The weight $\lambda_v(e)$ is $0$ for epochs $1$--$3$, increases linearly to $0.01$ over epochs $4$--$9$, and remains fixed thereafter.

\paragraph{Optimizer, model selection, and platform.}
Both stages use Adam ($\text{lr}=10^{-3}$, zero weight decay, batch size $2$ segments) and multiply the learning rate by $0.2$ every $15$ epochs. We reset the optimizer and scheduler between stages. On the standard and reversed splits, we pool TP, FP, and FN over all $24$ validation sequences after each epoch. We select the checkpoint with the highest validation IoU, using fixed TCD on reference-head scores for Stage~1 and complete TraCE for Stage~2. We select the earliest epoch in a tie. TCD receives no gradients. Single-run TraCE experiments use global seed $37$ and history-branch initialization seed $37131$, with deterministic PyTorch execution on a single NVIDIA RTX 3060 GPU (12\,GB), an Intel Core i9-9920X CPU, Python 3.10, PyTorch 2.5.1, and CUDA 11.8.

\paragraph{Evaluation metrics.}\label{app:metrics}
We evaluate raw-score baselines at a probability threshold of $0.5$ and complete TraCE using its binary TCD output. We pool TP, FP, and FN over all evaluated original events and compute
\begin{equation}
\begin{aligned}
  \mathrm{IoU} &= \frac{\mathrm{TP}}{\mathrm{TP}+\mathrm{FP}+\mathrm{FN}}, \\
  \mathrm{Precision} &= \frac{\mathrm{TP}}{\mathrm{TP}+\mathrm{FP}}, \quad
  \mathrm{Recall} = \frac{\mathrm{TP}}{\mathrm{TP}+\mathrm{FN}}.
\end{aligned}
\end{equation}
For window-level detection probability ($P_d$) and false-alarm rate ($F_a$), we divide each sequence into $50$\,ms windows. Let $\mathcal{O}$ denote all ground-truth target instance--window pairs, $G_o$ the ground-truth events of pair $o$, and $h_o$ the number of those events detected as foreground:
\begin{equation}
\begin{aligned}
  P_d^{1\mathrm{pt}} &= \frac{1}{|\mathcal{O}|}\sum_{o\in\mathcal{O}} \mathbf{1}[h_o \ge 1],\\
  P_d^{q} &= \frac{1}{|\mathcal{O}|}\sum_{o\in\mathcal{O}} \mathbf{1}\bigl[h_o \ge \lceil q|G_o|\rceil\bigr], \quad q \in \{0.25, 0.50\}.
\end{aligned}
\end{equation}
Let $C_{v,t}^{\mathrm{FP}}$ be the number of eight-connected false-positive pixel components in window $t$ of sequence $v$, and $T_v$ its window count. We define the false-alarm rate as
\begin{equation}
  F_a = \frac{\sum_v \sum_{t=1}^{T_v} C_{v,t}^{\mathrm{FP}}}{346 \cdot 260 \cdot \sum_v T_v}.
\end{equation}

\raggedbottom

\setlength{\intextsep}{7pt plus 1pt minus 1pt}

%==============================================================================

\section{Additional Experimental Analyses}
\label{app:experiments}
%==============================================================================

\subsection{Computational Efficiency}
\label{app:efficiency}

Table~\ref{tab:efficiency} reports model size and inference time per EV-UAV sequence.
We timed eight validation sequences on an RTX 3060 GPU with a batch size of one and a single CPU thread.
We took the median of five runs after warm-up for each sequence. Table entries give the mean of the eight medians.
The timings cover preprocessing, inference, and mapping predictions to the original events. They exclude disk I/O, model loading, and metric computation.
TraCE has $0.02$\,M more parameters than PACT and takes an additional $337.08$\,ms per sequence.\par

\begin{figure}[!htbp]
\captionsetup{type=table}
\centering
\small
\caption{Model size and inference latency on EV-UAV. SpTopoNet uses our reimplementation.}
\label{tab:efficiency}
\begin{tabular}{lcc}
\toprule
Method & Params.\ (M) $\downarrow$ & Time (ms/seq) $\downarrow$ \\
\midrule
YOLOv10-S~\cite{Wang2024YOLOv10} & 8.1 & 941.10 \\
EV-SpSegNet~\cite{Chen2025EVUAV} & 4.0 & 284.75 \\
SpTopoNet~\cite{He2026SpTopoNet} & 4.4 & 1214.73 \\
KPConv~\cite{Thomas2019KPConv} & 50.1 & 2056.43 \\
PACT~\cite{Guo2026PACT} & 0.69 & 716.56 \\
PointEvent~\cite{Wu2026PointEvent} & 0.06 & 93.94 \\
\textbf{TraCE} (Ours) & 0.71 & 1053.64 \\
\bottomrule
\end{tabular}
\end{figure}

\subsection{Motion-Guided and Stationary History Retrieval}
\label{app:motion_retrieval}
Table~\ref{tab:trace_motion_retrieval} compares the retrieval variants in Sec.~\ref{sec:tcd_analysis} of the main paper.
All three use the same frozen backbone, training budget, checkpoint selection rule, and random seed ($37$). The two variants with history also use the same history intervals, neighborhood dimensions, and aggregation layer.
Relative to the copied head without history, stationary retrieval ($\mathbf{v}=\mathbf{0}$) increased raw IoU by $2.78$ percentage points on the standard split and $6.61$ on the reversed split.
Replacing stationary retrieval with motion-guided retrieval increased raw IoU by a further $3.91$ and $8.95$ points, respectively. After TCD, the corresponding gains were $2.41$ and $4.12$ points. Motion-guided retrieval also reduced $F_a$ on both splits before and after decoding.

\begin{figure*}[!tbp]
\captionsetup{type=table}
\centering
\small
\setlength{\tabcolsep}{3.5pt}
\caption{History retrieval on EV-UAV (seed $37$). Raw predictions use a score threshold of $0.5$. Decoded predictions use TCD. IoU, precision, and recall are percentages. The unit for $F_a$ is $10^{-6}$.}
\label{tab:trace_motion_retrieval}
\begin{tabular}{@{}llrrrrrrrr@{}}
\toprule
& & \multicolumn{4}{c}{Raw predictions} & \multicolumn{4}{c}{Decoded predictions} \\
\cmidrule(lr){3-6}\cmidrule(lr){7-10}
Protocol & Retrieval
& IoU $\uparrow$ & Precision $\uparrow$ & Recall $\uparrow$ & $F_a$ $\downarrow$
& IoU $\uparrow$ & Precision $\uparrow$ & Recall $\uparrow$ & $F_a$ $\downarrow$ \\
\midrule
\multirow{3}{*}{Standard}
& No history (copied head)
& 74.55 & 79.42 & 92.40 & 44.259 & 85.43 & 89.95 & 94.44 & 28.542 \\
& Stationary ($\mathbf{v}=\mathbf{0}$)
& 77.33 & 80.75 & 94.80 & 41.320 & 87.20 & 92.10 & 94.25 & 17.842 \\
& Motion-guided (TraCE)
& \textbf{81.24} & \textbf{83.15} & \textbf{97.26} & \textbf{36.096}
& \textbf{89.61} & \textbf{94.59} & \textbf{94.45} & \textbf{8.656} \\
\midrule
\multirow{3}{*}{Reversed}
& No history (copied head)
& 53.56 & 59.82 & 83.66 & 94.727 & 71.26 & 91.53 & 76.29 & 31.145 \\
& Stationary ($\mathbf{v}=\mathbf{0}$)
& 60.17 & 67.25 & 85.10 & 65.284 & 73.74 & 91.85 & 78.90 & 16.423 \\
& Motion-guided (TraCE)
& \textbf{69.12} & \textbf{77.28} & \textbf{86.74} & \textbf{40.347}
& \textbf{77.86} & \textbf{92.55} & \textbf{83.07} & \textbf{6.100} \\
\bottomrule
\end{tabular}
\end{figure*}

\subsection{Parameter Sensitivity of TCD}
\label{app:sensitivity}
We varied one TCD parameter at a time and held the others at their default values (Table~\ref{tab:tcd_sensitivity}).
On both splits, IoU differed from the default by less than $0.9$ percentage points at the tested anchor thresholds ($0.9$, $0.95$, $0.99$) and tube radii ($4$, $5.5$, $7$\,px).
Across the five candidate thresholds from $0.001$ to $0.5$, the difference between the highest and lowest IoU was $0.09$ points on the standard split and $0.04$ on the reversed split.
As reported in Sec.~\ref{sec:tcd_analysis} of the main paper, approximately $94\%$ of recovered target events had scores between $0.5$ and $0.9$.

\begin{figure}[!htbp]
\captionsetup{type=table}
\centering
\caption{Sensitivity of TCD to individual hyperparameters (event-level IoU, \%). Default values are underlined.}
\label{tab:tcd_sensitivity}
\footnotesize
\renewcommand{\arraystretch}{0.95}
\setlength{\tabcolsep}{3.5pt}
\begin{tabular}{lccccc}
\toprule
\multicolumn{6}{l}{Tested values and resulting IoU} \\
\midrule
\multicolumn{6}{l}{Anchor threshold $\tau_h$} \\
Value & 0.8 & \underline{0.9} & 0.95 & 0.99 & \\
Std.  & 87.02 & 89.61 & 89.59 & 89.42 & \\
Rev.  & 76.99 & 77.86 & 77.74 & 77.05 & \\
\midrule
\multicolumn{6}{l}{Candidate threshold $\tau_\ell$} \\
Value & 0.001 & \underline{0.004} & 0.02 & 0.1 & 0.5 \\
Std.  & 89.56 & 89.61 & 89.63 & 89.64 & 89.55 \\
Rev.  & 77.86 & 77.86 & 77.88 & 77.90 & 77.88 \\
\midrule
\multicolumn{6}{l}{Recovery radius $\rho$ (px)} \\
Value & 3 & 4 & \underline{5.5} & 7 & 9 \\
Std.  & 88.37 & 89.12 & 89.61 & 89.07 & 87.28 \\
Rev.  & 76.69 & 77.55 & 77.86 & 77.42 & 76.05 \\
\midrule
\multicolumn{6}{l}{Max.\ linking gap $\Delta_{\max}$ (ms)} \\
Value & 8 & \underline{16} & 32 & & \\
Std.  & 88.26 & 89.61 & 89.31 & & \\
Rev.  & 76.31 & 77.86 & 77.52 & & \\
\midrule
\multicolumn{6}{l}{Filter window (ms)} \\
Value & 25 & \underline{50} & 100 & & \\
Std.  & 89.41 & 89.61 & 89.63 & & \\
Rev.  & 77.58 & 77.86 & 77.87 & & \\
\bottomrule
\end{tabular}
\end{figure}

\subsection{Dependence on the Score Source}
\label{app:score_source}

Table~\ref{tab:tcd_controls} of the main paper shows that TCD achieves higher IoU with TraCE scores than with PointEvent scores on both EV-UAV splits.
Table~\ref{tab:tcd_compat} compares anchor selection and event recovery for the two score sources.
Both score sources yielded similar fractions of target-aligned trajectories ($93.4$--$94.5\%$).
TraCE achieved higher anchor recall than PointEvent on the standard split ($89.86\%$ vs.\ $84.12\%$) and the reversed split ($77.56\%$ vs.\ $67.03\%$).
On the standard split, TCD recovered $3{,}410$ target events at $83.1\%$ precision with TraCE scores, compared with $577$ at $63.1\%$ with PointEvent scores.
On the reversed split, TCD recovered $15{,}739$ target events at $77.8\%$ precision with TraCE scores, compared with $10{,}251$ at $62.4\%$ with PointEvent scores.\par

\begin{figure}[!htbp]
\captionsetup{type=table}
\centering
\caption{Anchor coverage, target-track fractions, and recovery statistics for PointEvent vs.\ TraCE scores.}
\label{tab:tcd_compat}
\footnotesize
\setlength{\tabcolsep}{2pt}
\begin{tabular}{@{}lcccc@{}}
\toprule
 & \multicolumn{2}{c}{Standard} & \multicolumn{2}{c}{Reversed} \\
\cmidrule(lr){2-3}\cmidrule(lr){4-5}
 & PointEvent & TraCE & PointEvent & TraCE \\
\midrule
Anchor precision (\%) & 94.85 & 94.84 & 87.82 & 93.19 \\
Anchor recall (\%) & 84.12 & 89.86 & 67.03 & 77.56 \\
Target-track fraction (\%) & 93.4 & 94.5 & 93.5 & 94.5 \\
Recovered target events & 577 & 3{,}410 & 10{,}251 & 15{,}739 \\
Recovery precision (\%) & 63.1 & 83.1 & 62.4 & 77.8 \\
\bottomrule
\end{tabular}
\end{figure}

%==============================================================================
\section{Training Subsets, Update Counts, and Anchor Coverage}
\label{app:low_data}
%==============================================================================

We evaluate TraCE on a fixed partition of the EV-UAV test pool containing $12$ training and $12$ test sequences (Partition~04, split seed $37$).
Stage~1 passes its final-epoch weights to Stage~2, and evaluation uses the final-epoch Stage~2 weights with all TCD hyperparameters fixed.
Table~\ref{tab:low_data_aligned} reports results for four training subsets.

\begin{figure*}[!tbp]
\captionsetup{type=table}
\centering
\small
\setlength{\tabcolsep}{3.5pt}
\caption{Low-data stress test on Partition~04 with $12$ fixed test sequences and final-epoch checkpoints. Fixed-50 uses $50$ epochs per stage on seed $37$. Update-Matched uses approximately $650$ updates per stage. The final two columns report mean $\pm$ sample SD over seeds $\{37,42,100\}$. FG denotes foreground events. IoU is in \%.}
\label{tab:low_data_aligned}
\resizebox{\textwidth}{!}{%
\begin{tabular}{@{}lrrr|rrr|rrr|rr@{}}
\toprule
& & & & \multicolumn{3}{c|}{Fixed-50 (seed 37)} & \multicolumn{3}{c|}{Update-Matched (seed 37)} & \multicolumn{2}{c}{Matched (3 seeds)} \\
\cmidrule(lr){5-7}\cmidrule(lr){8-10}\cmidrule(lr){11-12}
Training subset & \#Seq & Events & FG & Upd. & Raw & Full & Ep / Upd. & Raw & Full & Raw IoU & Full IoU \\
\midrule
All 12             & 12 & 1.73M & 40.1k & 650 & 81.20 & 84.98 & 50 / 650  & 81.20 & 84.98 & $75.80 \pm 4.68$ & $\mathbf{86.95 \pm 1.73}$ \\
Remove 022/023     & 10 & 0.51M & 30.2k & 300 & 83.13 & 77.23 & 108 / 648 & 85.78 & 87.20 & $84.04 \pm 2.33$ & $85.91 \pm 2.74$ \\
Remove 008/022/023 &  9 & 0.23M & 28.0k & 250 & 81.42 & 57.08 & 130 / 650 & 85.38 & 85.59 & $85.07 \pm 0.62$ & $85.32 \pm 2.15$ \\
Only 008/022/023   &  3 & 1.51M & 12.1k & 450 & 63.62 & 50.08 & 72 / 648  & 61.01 & 53.75 & $53.41 \pm 9.03$ & $43.27 \pm 10.36$ \\
\bottomrule
\end{tabular}%
}
\end{figure*}

\paragraph{Training subsets and optimizer updates.}
Three sequences in the $12$-sequence training pool (\texttt{008}, \texttt{022}, and \texttt{023}) contain $87\%$ of its total events ($1.51$\,M) and $30\%$ of its foreground events ($12.1$\,k).
Removing these sequences reduces optimizer updates per stage from $650$ to $250$ under the fixed $50$-epoch schedule.
We compare this Fixed-50 schedule on seed $37$ with an Update-Matched schedule that gives each subset approximately $650$ updates per stage.
For Update-Matched runs, we scale the epoch counts and learning-rate and velocity-loss schedules proportionally and use three training seeds ($37$, $42$, and $100$).

\paragraph{Results for subsets of nine and ten sequences.}
For \texttt{Remove 008/022/023}, the Fixed-50 run ($250$ updates per stage, seed $37$) achieves $81.42\%$ Raw IoU and $57.08\%$ Full IoU, a decrease of $24.34$ percentage points after TCD.
Increasing training to $130$ epochs and $650$ updates per stage raises Full IoU to $85.59\%$, an increase of $28.51$ percentage points over the Fixed-50 result on the same seed.
The three-seed Full IoU is $85.32 \pm 2.15\%$, compared with $86.95 \pm 1.73\%$ for \texttt{All 12}, while the training subset contains $87\%$ fewer events.
For \texttt{Remove 022/023}, Full IoU increases from $77.23\%$ to $87.20\%$ on seed $37$, and the Update-Matched three-seed result is $85.91 \pm 2.74\%$.

\paragraph{Training on three sequences.}
The \texttt{Only 008/022/023} subset contains $1.51$\,M total events and $12.1$\,k foreground events.
With Update-Matched training, its three-seed Full IoU is $43.27 \pm 10.36\%$, compared with $53.41 \pm 9.03\%$ Raw IoU.
Full IoU is lower than Raw IoU on all three seeds.

\begin{figure*}[!tbp]
\captionsetup{type=figure}
\centering
\includegraphics[width=\textwidth]{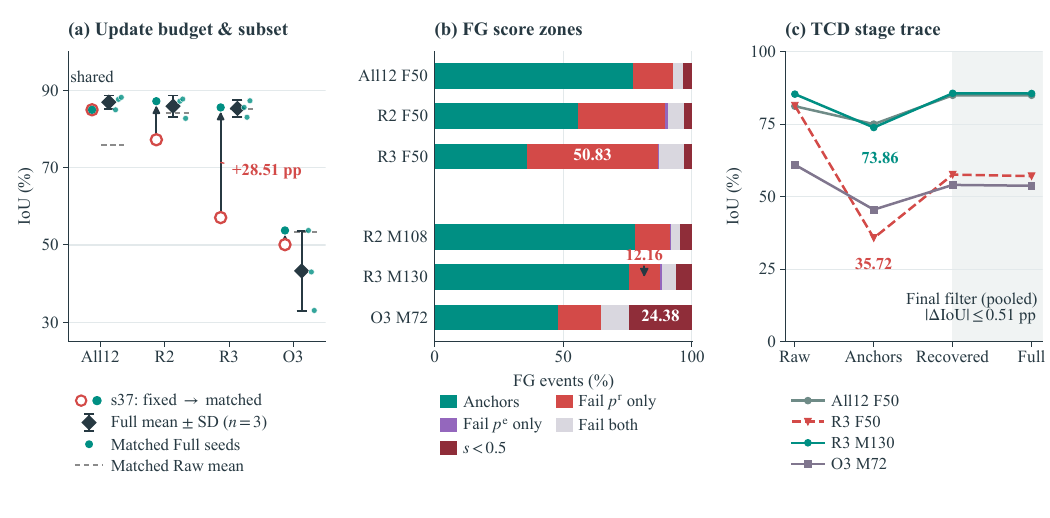}
\caption{Low-data results on Partition~04. \texttt{All12} uses all $12$ training sequences. \texttt{R2} and \texttt{R3} exclude sequences \texttt{022/023} and \texttt{008/022/023}, respectively. \texttt{O3} uses the three sequences excluded from \texttt{R3}.
\textbf{(a)} Open red and filled teal circles show Full IoU for Fixed-50 and Update-Matched training on seed $37$, respectively. Diamonds and error bars show the Update-Matched three-seed mean and sample SD. Small teal points show individual seeds, and dashed gray lines show mean Raw IoU.
\textbf{(b)} Foreground score groups for $N=31{,}303$ ground-truth foreground events on seed $37$. F50 denotes $50$ epochs per stage. M108, M130, and M72 denote the epoch counts under Update-Matched training. Exclusive head failures refer to Raw-positive events that miss the corresponding head's $0.9$ anchor threshold.
\textbf{(c)} IoU at the Raw, Anchors, Recovered, and Full stages on seed $37$. The shaded region spans the final fragment-filtering step.}
\label{fig:low_data_diagnostics}
\end{figure*}

Figure~\ref{fig:low_data_diagnostics} summarizes the update-budget comparison, foreground scores, and decoding stages.

\begin{figure*}[!tbp]
\captionsetup{type=table}
\centering
\small
\setlength{\tabcolsep}{4pt}
\caption{Foreground score groups and event-level IoU for seed $37$. The denominator for each score-group percentage is the full set of $31{,}303$ ground-truth foreground events. $\mathrm{Raw}^{+}\setminus\mathcal{A}$ denotes raw positives ($\bar{s}_q\ge0.5$) that did not qualify as anchors. The next two columns give the percentages that missed the $0.9$ threshold on the indicated head alone. The last four columns report IoU (\%) for raw predictions, anchors, predictions after recovery, and the final filtered output.}
\label{tab:low_data_mechanism}
\begin{tabular}{@{}l|rrrrr|rrrr@{}}
\toprule
& \multicolumn{5}{c|}{Foreground score groups (\%)} & \multicolumn{4}{c}{Stage-wise TCD IoU (\%)} \\
\cmidrule(lr){2-6}\cmidrule(lr){7-10}
Model (seed 37) & $\bar{s}<0.5$ & $\mathrm{Raw}^{+}\setminus\mathcal{A}$ & Fail $p^{\mathrm r}$ & Fail $p^{\mathrm e}$ & Anchor & Raw & Anchors & Recov. & Full \\
\midrule
All 12 (F50)             &  3.35 & 19.46 & 15.33 & 0.14 & 77.18 & 81.20 & 75.02 & 84.97 & 84.98 \\
Remove 022/023 (F50)     &  2.96 & 41.27 & 33.93 & 1.02 & 55.77 & 83.13 & 55.18 & 77.53 & 77.23 \\
Remove 008/022/023 (F50) &  2.98 & 60.97 & 50.83 & 0.21 & 36.04 & 81.42 & 35.72 & 57.59 & 57.08 \\
\midrule
Remove 022/023 (M108)    &  4.52 & 17.56 & 13.51 & 0.43 & 77.92 & 85.78 & 76.31 & 87.29 & 87.20 \\
Remove 008/022/023 (M130)&  6.32 & 18.29 & 12.16 & 0.89 & 75.40 & 85.38 & 73.86 & 85.66 & 85.59 \\
Only 008/022/023 (M72)   & 24.38 & 27.77 & 16.71 & 0.10 & 47.85 & 61.01 & 45.52 & 54.05 & 53.75 \\
\bottomrule
\end{tabular}
\end{figure*}

%==============================================================================

\paragraph{Foreground scores and decoding stages.}
Table~\ref{tab:low_data_mechanism} groups the $31{,}303$ ground-truth foreground events by score and reports IoU at each decoding stage for seed $37$.
Among foreground events classified as positive at $\bar{s}_q\ge0.5$, an event can miss the anchor threshold on the reference head alone ($p^{\mathrm r}<0.9$, $p^{\mathrm e}\ge0.9$), on the enhanced head alone ($p^{\mathrm r}\ge0.9$, $0.5\le p^{\mathrm e}<0.9$), or on both heads.

For \texttt{Remove 008/022/023 (F50)}, $60.97\%$ of all foreground events passed the raw threshold but did not qualify as anchors. Of all foreground events, $50.83\%$ missed the anchor threshold on the reference head alone and $0.21\%$ on the enhanced head alone.
Anchors cover $36.04\%$ of foreground events and achieve $35.72\%$ IoU.
Filtering reduced IoU from $57.59\%$ to $57.08\%$ in this run. Across the six models, the largest absolute change in IoU after filtering was $0.51$ percentage points.
An auxiliary ablation that bypasses the minimum support criteria for trajectory construction changes pre-filter IoU by $0.24$--$2.13$ percentage points across these models.

For the Update-Matched \texttt{Remove 008/022/023 (M130)} run, the fraction failing only the reference-head threshold decreases from $50.83\%$ to $12.16\%$.
Anchor coverage increases to $75.40\%$, Anchor IoU increases to $73.86\%$, and Full IoU reaches $85.59\%$.
For \texttt{Only 008/022/023 (M72)}, $24.38\%$ of foreground events score below $0.5$, compared with $3.0\%$--$6.3\%$ for the other five models.

\section{Additional Qualitative Results and Failure Analysis}
\label{app:qualitative}
%==============================================================================

\paragraph{Standard EV-UAV split.}

\begin{figure*}[!tbp]
\captionsetup{type=figure}
\centering
\includegraphics[width=\textwidth]{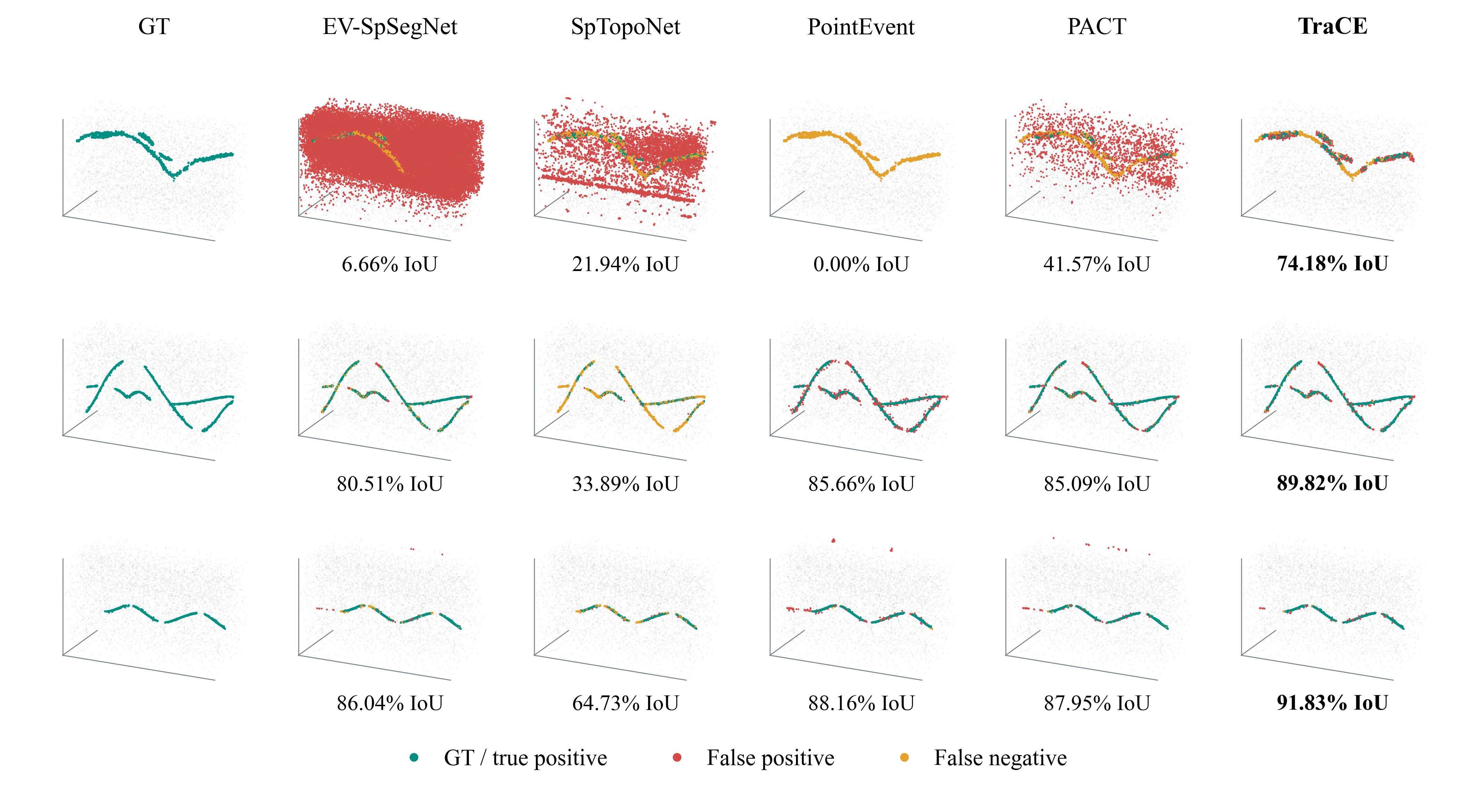}
\caption{Additional qualitative comparisons on the standard EV-UAV split ($99 \rightarrow 24$). Rows show heavy background clutter (top), intersecting trajectories (middle), and intermittent target responses (bottom). SpTopoNet uses our reimplementation.}
\label{fig:sup_normal}
\end{figure*}

Figure~\ref{fig:sup_normal} compares event-level predictions under the standard protocol ($99 \rightarrow 24$). In the first row of Fig.~\ref{fig:sup_normal}, EV-SpSegNet ($6.66\%$ IoU), SpTopoNet ($21.94\%$), and PACT ($41.57\%$) produce background false positives, while PointEvent misses all target events ($0.00\%$). TraCE retains the target trace with $74.18\%$ IoU.

\paragraph{Reversed EV-UAV split.}

\begin{figure*}[!tbp]
\captionsetup{type=figure}
\centering
\includegraphics[width=\textwidth]{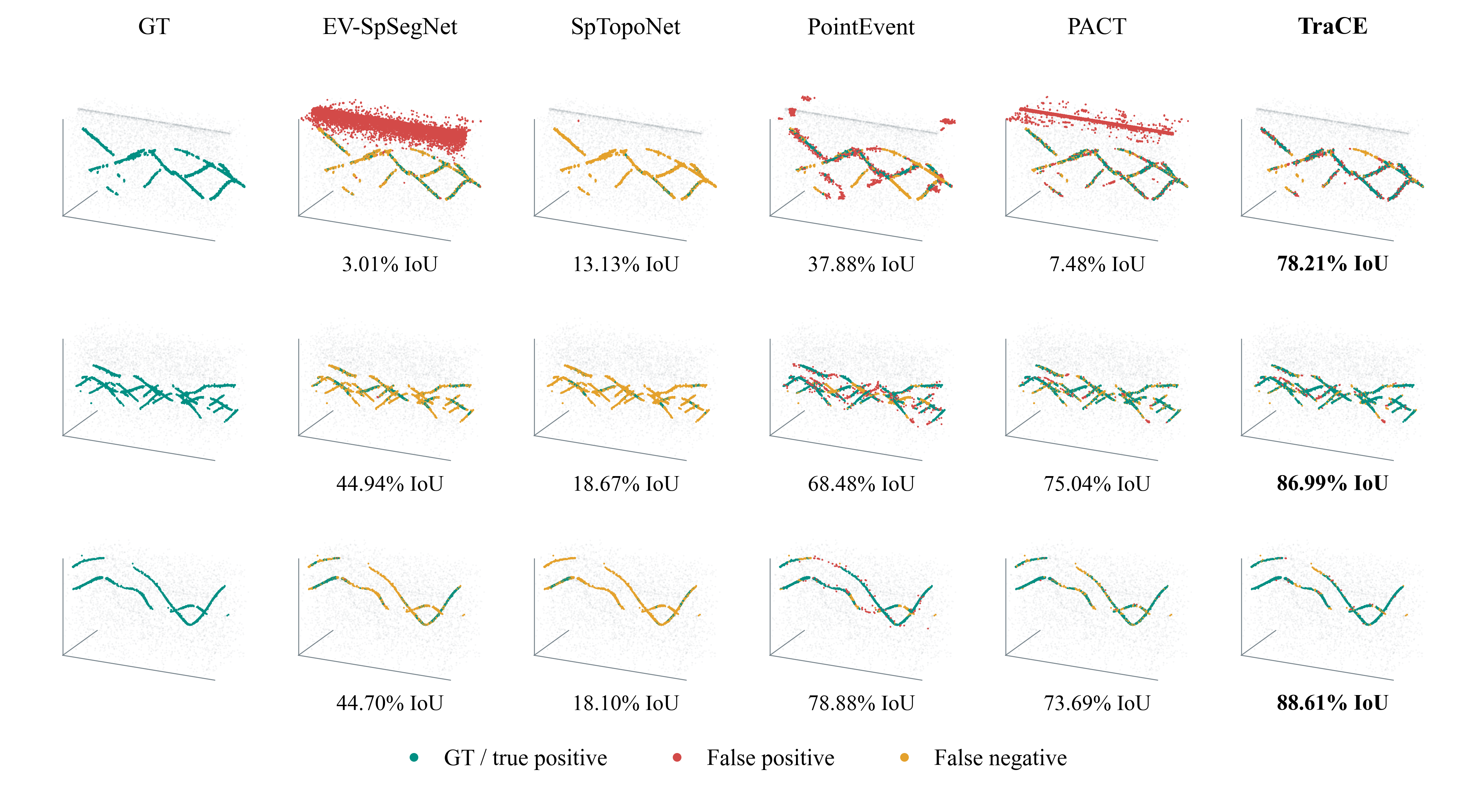}
\caption{Additional qualitative comparisons on the reversed EV-UAV split ($24 \rightarrow 99$), showing a structured background band (top) and intersecting target trajectories (middle and bottom). SpTopoNet uses our reimplementation.}
\label{fig:sup_reversed}
\end{figure*}

Figure~\ref{fig:sup_reversed} compares event-level predictions under the reversed protocol ($24 \rightarrow 99$). In the first row of Fig.~\ref{fig:sup_reversed}, TraCE suppresses the upper background band visible in the EV-SpSegNet ($3.01\%$) and PACT ($7.48\%$) predictions and achieves $78.21\%$ IoU.
Rows~2--3 of both figures show intersecting trajectories and intervals with sparse target responses. In these four examples, TraCE achieves event-level IoUs ranging from $86.99\%$ to $91.83\%$.

\paragraph{Failure case analysis.}

\begin{figure*}[!tbp]
\captionsetup{type=figure}
\centering
\includegraphics[width=0.85\textwidth]{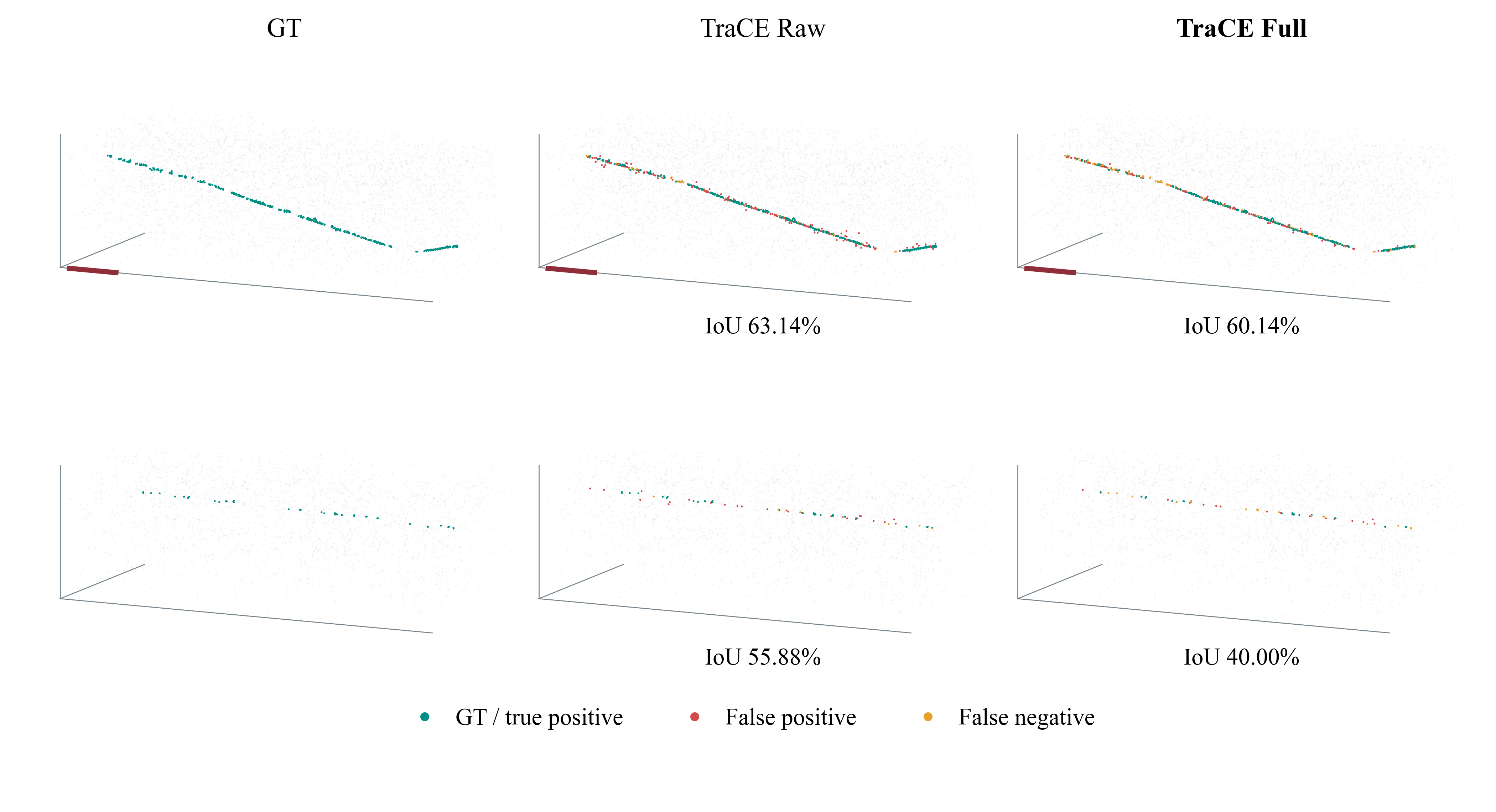}
\caption{Qualitative example of reduced IoU after TCD. The top row shows the full sequence. The dark red bar marks the interval enlarged in the bottom row.}
\label{fig:sup_failure}
\end{figure*}

Figure~\ref{fig:sup_failure} shows an example in which TCD reduces event-level IoU. Over the full sequence, raw thresholding at $0.5$ (\emph{TraCE Raw}) achieves $63.14\%$ IoU, compared with $60.14\%$ for TCD (\emph{TraCE Full}).
The interval marked by the red bar contains isolated, widely spaced target events. Within this interval, raw thresholding achieves $55.88\%$ IoU, while TCD achieves $40.00\%$. In the enlarged interval, TCD removes some target events detected by raw thresholding.\par

\section{Limitations}

\paragraph{Anchor support.}
TCD can recover a candidate only if it falls inside the tube of a supported trajectory. With the parameters in Table~\ref{tab:trace_impl_params}, a trajectory requires at least four anchor events in at least two time bins.

\paragraph{Motion and spatial scale.}
MCHR uses linear backtracing, and TCD linearly interpolates trajectory centers across temporal gaps. Abrupt changes in direction can increase the error in the predicted or interpolated position. The reported pixel-space tolerances apply to EV-UAV recordings at $346\times260$ pixels, where targets average $6.8\times5.4$\,px.

\paragraph{Stationary-camera evaluation.}
All evaluations use EV-UAV's stationary DAVIS346 recordings.

\paragraph{Offline decoding.}
TCD operates offline on complete sequences. The implementation uses a single CPU thread for trajectory construction, recovery, and filtering. Appendix~\ref{app:efficiency} reports per-sequence latency.


\begin{thebibliography}{28}
\providecommand{\natexlab}[1]{#1}
\providecommand{\url}[1]{\texttt{#1}}
\expandafter\ifx\csname urlstyle\endcsname\relax
  \providecommand{\doi}[1]{doi: #1}\else
  \providecommand{\doi}{doi: \begingroup \urlstyle{rm}\Url}\fi

\bibitem[Benosman et~al.(2014)Benosman, Clercq, Lagorce, Ieng, and
  Bartolozzi]{Benosman2014Flow}
Ryad Benosman, Charles Clercq, Xavier Lagorce, Sio-Hoi Ieng, and Chiara
  Bartolozzi.
\newblock Event-based visual flow.
\newblock \emph{IEEE Transactions on Neural Networks and Learning Systems},
  25\penalty0 (2):\penalty0 407--417, 2014.

\bibitem[Chen et~al.(2025)Chen, Xiao, Dai, He, Li, and An]{Chen2025EVUAV}
Nuo Chen, Chao Xiao, Yimian Dai, Shiman He, Miao Li, and Wei An.
\newblock Event-based tiny object detection: A benchmark dataset and baseline.
\newblock In \emph{Proceedings of the IEEE/CVF International Conference on
  Computer Vision (ICCV)}, pages 7209--7218, 2025.

\bibitem[Cordone et~al.(2022)Cordone, Miramond, and Thierion]{Cordone2022SNN}
Lo{\"i}c Cordone, Beno{\^i}t Miramond, and Philippe Thierion.
\newblock Object detection with spiking neural networks on automotive event
  data.
\newblock In \emph{Proceedings of the International Joint Conference on Neural
  Networks (IJCNN)}, pages 1--8, 2022.

\bibitem[de~Tournemire et~al.(2020)de~Tournemire, Nitti, Perot, Migliore, and
  Sironi]{DeTournemire2020Dataset}
Pierre de Tournemire, Davide Nitti, Etienne Perot, Davide Migliore, and Amos
  Sironi.
\newblock A large scale event-based detection dataset for automotive.
\newblock arXiv preprint arXiv:2001.08499, 2020.

\bibitem[Gallego et~al.(2022)Gallego, Delbr{\"u}ck, Orchard, Bartolozzi, Taba,
  Censi, Leutenegger, Davison, Conradt, Daniilidis, and
  Scaramuzza]{Gallego2022Survey}
Guillermo Gallego, Tobi Delbr{\"u}ck, Garrick Orchard, Chiara Bartolozzi, Brian
  Taba, Andrea Censi, Stefan Leutenegger, Andrew~J. Davison, J{\"o}rg Conradt,
  Kostas Daniilidis, and Davide Scaramuzza.
\newblock Event-based vision: A survey.
\newblock \emph{IEEE Transactions on Pattern Analysis and Machine
  Intelligence}, 44\penalty0 (1):\penalty0 154--180, 2022.

\bibitem[Gehrig and Scaramuzza(2023)]{Gehrig2023RVT}
Mathias Gehrig and Davide Scaramuzza.
\newblock Recurrent vision transformers for object detection with event
  cameras.
\newblock In \emph{Proceedings of the IEEE/CVF Conference on Computer Vision
  and Pattern Recognition (CVPR)}, pages 13884--13893, 2023.

\bibitem[Gu and Dao(2024)]{Gu2023Mamba}
Albert Gu and Tri Dao.
\newblock {Mamba}: Linear-time sequence modeling with selective state spaces.
\newblock In \emph{Conference on Language Modeling (COLM)}, 2024.

\bibitem[Guo et~al.(2026)Guo, Cai, and Quan]{Guo2026PACT}
Wen Guo, Fulong Cai, and Wuzhou Quan.
\newblock Following the flow: Advection-consistent modeling for event-based
  small object detection.
\newblock In \emph{Computer Vision -- ECCV 2026}, pages 437--454, Cham, 2026.
  Springer.

\bibitem[He et~al.(2026)He, Chen, Ying, Luo, Shi, Lin, and Li]{He2026SpTopoNet}
Shiman He, Nuo Chen, Xinyi Ying, Yihang Luo, Yangsi Shi, Zaiping Lin, and Miao
  Li.
\newblock Towards persistence: Learning topological constraints for event-based
  small object detection.
\newblock In \emph{Proceedings of the IEEE/CVF Conference on Computer Vision
  and Pattern Recognition (CVPR)}, pages 22291--22300, 2026.

\bibitem[Li et~al.(2022)Li, Li, Zhu, Xiang, Huang, and Tian]{Li2022ASTM}
Jianing Li, Jia Li, Lin Zhu, Xijie Xiang, Tiejun Huang, and Yonghong Tian.
\newblock Asynchronous spatio-temporal memory network for continuous
  event-based object detection.
\newblock \emph{IEEE Transactions on Image Processing}, 31:\penalty0
  2975--2987, 2022.

\bibitem[Lu et~al.(2021)Lu, Zhou, and Shen]{Lu2021Cascaded}
Xiuyuan Lu, Yi Zhou, and Shaojie Shen.
\newblock Event-based motion segmentation by cascaded two-level multi-model
  fitting.
\newblock In \emph{Proceedings of the IEEE/RSJ International Conference on
  Intelligent Robots and Systems (IROS)}, pages 4445--4452, 2021.

\bibitem[Luo et~al.(2024)Luo, Yao, Chou, Xu, and Li]{Luo2024SpikeYOLO}
Xinhao Luo, Man Yao, Yuhong Chou, Bo Xu, and Guoqi Li.
\newblock Integer-valued training and spike-driven inference spiking neural
  network for high-performance and energy-efficient object detection.
\newblock In \emph{Computer Vision -- ECCV 2024}, pages 253--272, Cham, 2024.
  Springer.

\bibitem[Magrini et~al.(2025{\natexlab{a}})Magrini, Becattini, Colombo, and
  Pala]{Magrini2025EVFlying}
Gabriele Magrini, Federico Becattini, Giovanni Colombo, and Pietro Pala.
\newblock {EV-Flying}: An event-based dataset for in-the-wild recognition of
  flying objects.
\newblock In \emph{Proceedings of the IEEE/CVF Conference on Computer Vision
  and Pattern Recognition Workshops (CVPRW)}, pages 4986--4994,
  2025{\natexlab{a}}.

\bibitem[Magrini et~al.(2025{\natexlab{b}})Magrini, Becattini, Pala, {Del
  Bimbo}, and Porta]{Magrini2024NeRDD}
Gabriele Magrini, Federico Becattini, Pietro Pala, Alberto {Del Bimbo}, and
  Antonio Porta.
\newblock Neuromorphic drone detection: An event-{RGB} multimodal approach.
\newblock In \emph{Computer Vision -- ECCV 2024 Workshops}, pages 259--275,
  Cham, 2025{\natexlab{b}}. Springer.

\bibitem[Mandula et~al.(2024)Mandula, K{\"u}hne, Pascarella, and
  Magno]{Mandula2024UAV}
Jakub Mandula, Jonas K{\"u}hne, Luca Pascarella, and Michele Magno.
\newblock Towards real-time fast unmanned aerial vehicle detection using
  dynamic vision sensors.
\newblock In \emph{Proceedings of the IEEE International Instrumentation and
  Measurement Technology Conference (I2MTC)}, pages 1--6, 2024.

\bibitem[Mitrokhin et~al.(2020)Mitrokhin, Hua, Ferm{\"u}ller, and
  Aloimonos]{Mitrokhin2020EventSurfaces}
Anton Mitrokhin, Zhiyuan Hua, Cornelia Ferm{\"u}ller, and Yiannis Aloimonos.
\newblock Learning visual motion segmentation using event surfaces.
\newblock In \emph{Proceedings of the IEEE/CVF Conference on Computer Vision
  and Pattern Recognition (CVPR)}, pages 14414--14423, 2020.

\bibitem[Mondal et~al.(2021)Mondal, {Shashant R}, Giraldo, Bouwmans, and
  Chowdhury]{Mondal2021GraphClustering}
Anindya Mondal, {Shashant R}, Jhony~H. Giraldo, Thierry Bouwmans, and Ananda~S.
  Chowdhury.
\newblock Moving object detection for event-based vision using graph spectral
  clustering.
\newblock In \emph{Proceedings of the IEEE/CVF International Conference on
  Computer Vision Workshops (ICCVW)}, pages 876--884, 2021.

\bibitem[Peng et~al.(2023)Peng, Zhang, Xiong, Sun, and Wu]{Peng2023GET}
Yansong Peng, Yueyi Zhang, Zhiwei Xiong, Xiaoyan Sun, and Feng Wu.
\newblock {GET}: Group event transformer for event-based vision.
\newblock In \emph{Proceedings of the IEEE/CVF International Conference on
  Computer Vision (ICCV)}, pages 6038--6048, 2023.

\bibitem[Peng et~al.(2024)Peng, Li, Zhang, Sun, and Wu]{Peng2024SAST}
Yansong Peng, Hebei Li, Yueyi Zhang, Xiaoyan Sun, and Feng Wu.
\newblock Scene adaptive sparse transformer for event-based object detection.
\newblock In \emph{Proceedings of the IEEE/CVF Conference on Computer Vision
  and Pattern Recognition (CVPR)}, pages 16794--16804, 2024.

\bibitem[Perot et~al.(2020)Perot, de~Tournemire, Nitti, Masci, and
  Sironi]{Perot2020RED}
Etienne Perot, Pierre de Tournemire, Davide Nitti, Jonathan Masci, and Amos
  Sironi.
\newblock Learning to detect objects with a 1 megapixel event camera.
\newblock In \emph{Advances in Neural Information Processing Systems
  (NeurIPS)}, pages 16639--16652, 2020.

\bibitem[Schaefer et~al.(2022)Schaefer, Gehrig, and
  Scaramuzza]{Schaefer2022AEGNN}
Simon Schaefer, Daniel Gehrig, and Davide Scaramuzza.
\newblock {AEGNN}: Asynchronous event-based graph neural networks.
\newblock In \emph{Proceedings of the IEEE/CVF Conference on Computer Vision
  and Pattern Recognition (CVPR)}, pages 12371--12381, 2022.

\bibitem[Su et~al.(2023)Su, Chou, Hu, Li, Mei, Zhang, and Li]{Su2023EMSYOLO}
Qiaoyi Su, Yuhong Chou, Yifan Hu, Jianing Li, Shijie Mei, Ziyang Zhang, and
  Guoqi Li.
\newblock Deep directly-trained spiking neural networks for object detection.
\newblock In \emph{Proceedings of the IEEE/CVF International Conference on
  Computer Vision (ICCV)}, pages 6555--6565, 2023.

\bibitem[Sun et~al.(2022)Sun, Hou, Wang, Deng, and Li]{Sun2022SmallObjects}
Zhezheng Sun, Chuantong Hou, Longguang Wang, Xinpu Deng, and Miao Li.
\newblock Event-based motion segmentation of small objects in the wild.
\newblock \emph{Electronics Letters}, 58\penalty0 (19):\penalty0 726--728,
  2022.

\bibitem[Thomas et~al.(2019)Thomas, Qi, Deschaud, Marcotegui, Goulette, and
  Guibas]{Thomas2019KPConv}
Hugues Thomas, Charles~R. Qi, Jean-Emmanuel Deschaud, Beatriz Marcotegui,
  Fran{\c{c}}ois Goulette, and Leonidas~J. Guibas.
\newblock {KPConv}: Flexible and deformable convolution for point clouds.
\newblock In \emph{Proceedings of the IEEE/CVF International Conference on
  Computer Vision (ICCV)}, pages 6411--6420, 2019.

\bibitem[Wang et~al.(2024)Wang, Chen, Liu, Chen, Lin, Han, and
  Ding]{Wang2024YOLOv10}
Ao Wang, Hui Chen, Lihao Liu, Kai Chen, Zijia Lin, Jungong Han, and Guiguang
  Ding.
\newblock {YOLOv10}: Real-time end-to-end object detection.
\newblock In \emph{Advances in Neural Information Processing Systems
  (NeurIPS)}, pages 107984--108011, 2024.

\bibitem[Wang et~al.(2025)Wang, Jin, Wu, Zhang, Zhu, Jiang, and
  Tian]{Wang2025Heat}
Xiao Wang, Yu Jin, Wentao Wu, Wei Zhang, Lin Zhu, Bo Jiang, and Yonghong Tian.
\newblock Object detection using event camera: A {MoE} heat conduction based
  detector and a new benchmark dataset.
\newblock In \emph{Proceedings of the IEEE/CVF Conference on Computer Vision
  and Pattern Recognition (CVPR)}, pages 29321--29330, 2025.

\bibitem[Wu et~al.(2026)Wu, Jia, Yan, Zhang, Zang, Chen, and
  Han]{Wu2026PointEvent}
Zongze Wu, Baofeng Jia, Weiqi Yan, Jingyuan Zhang, Yu Zang, Xiaoyu Chen, and
  Jing Han.
\newblock {PointEvent}: Rethinking event-based tiny object detection via
  serialized motion evidence accumulation.
\newblock arXiv preprint arXiv:2609.20066, 2026.

\bibitem[Zhou et~al.(2023)Zhou, Gallego, Lu, Liu, and Shen]{Zhou2023GraphCuts}
Yi Zhou, Guillermo Gallego, Xiuyuan Lu, Siqi Liu, and Shaojie Shen.
\newblock Event-based motion segmentation with spatio-temporal graph cuts.
\newblock \emph{IEEE Transactions on Neural Networks and Learning Systems},
  34\penalty0 (8):\penalty0 4868--4880, 2023.

\end{thebibliography}
\end{document}